\documentclass[letterpaper]{article} 
\usepackage{aaai2027}  
\usepackage[hyphens]{url}  
\usepackage{graphicx} 
\usepackage{natbib}  
\usepackage{caption} 
\usepackage{booktabs}

\usepackage{amsmath}
\usepackage{amssymb}

\usepackage{siunitx}

\nocopyright

\newcommand{\techappendix}[1]{\hyperref[#1]{Technical Appendix~\ref*{#1}}}
\newcommand{\extendednote}{}

\makeatletter
\AddToHook{begindocument}[extended/hide]{%
  \expandafter\let\expandafter\ext@hyperver\csname ver@hyperref.sty\endcsname
  \expandafter\let\csname ver@hyperref.sty\endcsname\relax}
\AddToHook{begindocument}[extended/show]{%
  \expandafter\let\csname ver@hyperref.sty\endcsname\ext@hyperver}
\DeclareHookRule{begindocument}{extended/hide}{before}{aaai2027}
\DeclareHookRule{begindocument}{extended/show}{after}{aaai2027}
\makeatother
\usepackage[colorlinks=true,linkcolor=blue!55!black,citecolor=blue!55!black,urlcolor=blue!55!black]{hyperref}

\newcommand{\appendixtocentry}[3]{%
  \par\noindent\hyperref[#3]{{\bfseries\makebox[2.3em][l]{#1}#2}}\nobreak\dotfill\nobreak\pageref{#3}\par}
\newcommand{\appendixtocsubentry}[2]{%
  \par\noindent\hspace*{4.0em}\hyperref[#2]{\footnotesize #1}\nobreak\dotfill\nobreak{\footnotesize\pageref{#2}}\par}
\newcommand{\appendixsection}[2]{\section{#1}\label{#2}}
\newcommand{\appendixparagraph}[2]{\phantomsection\paragraph{#1}\label{#2}}

\title{PeptSol: An Open Benchmark for Organic-Solvent Solubility of Protected Peptide Intermediates}

\author{
    Alexander Arjun Lobo,
    Marc Saouda,
    Urvi Awasthi,
    Leonid Zhukov
}
\affiliations{
    BCG X AI Science Institute\\
    \{Lobo.Alexander, Saouda.Marc, Awasthi.Urvi, Zhukov.Leonid\}@bcg.com
}

\begin{document}

\maketitle
\pagestyle{plain}

\begin{abstract}
Liquid-phase peptide synthesis (LPPS) offers a scalable route to peptide
manufacturing, but route development still depends on empirical solvent
screens because each protected intermediate must be soluble for reaction and
recoverable for purification. Protecting groups, terminal modifications,
and noncanonical residues that govern this behaviour are poorly represented
in existing peptide property benchmarks. We introduce \textbf{PeptSol}, an open
benchmark of \num{1388} hand-curated protected-peptide solubility observations
with chemistry-aware splits and strong fingerprint baselines. The corpus is
narrowly sampled: \num{92.5}\% of observations come from one historical
research programme. Across seven frozen molecular encoders, PeptideCLM-2
reaches binary macro-F1 of \num{0.843} on the historical subset and
\num{0.824} on the augmented corpus under parent-peptide-held-out evaluation.
Under the shared XGBoost head, no encoder establishes an improvement over
fingerprints with explicit molecular descriptors; rankings vary across tasks
and splits. The dataset, reproducible evaluation protocol, and baseline study
establish a shared benchmark for evaluating molecular representations for
protected-peptide chemistry.
\end{abstract}



\section{Introduction}
\label{sec:intro}

Peptides are an established therapeutic modality across metabolic disease,
oncology, infectious disease, and other areas, and advances in modification,
delivery, and synthesis continue to broaden the kinds of peptide that can be
developed~\citep{lau2018therapeutic,muttenthaler2021trends,wang2022therapeutic}.
That progress shifts attention from whether a peptide can be discovered to
whether it can be manufactured reliably and at useful scale. Unlike a
discovery assay that evaluates one finished sequence, a synthetic route must
work at every intermediate. A weak coupling, poorly soluble reaction mixture,
or difficult isolation can reduce purity and yield at each step, and those
losses compound across the chain~\citep{bray2003manufacture,isidrollobet2019sustainability}.

Liquid-phase peptide synthesis (LPPS) is an appealing response to this
manufacturing pressure. LPPS keeps the growing chain in solution, avoids an
insoluble resin, and supports scalable strategies that use fewer excess
reagents and solvents than conventional solid-phase
workflows~\citep{okada_2013_lpps,sharma2022lpps}. The trade-off is that separation can
no longer be reduced to filtering and washing a resin. After each coupling,
the protected intermediate must be recovered from a mixture of reagents,
by-products, and solvent. A useful LPPS route therefore depends on several
linked outcomes: efficient and selective coupling, sufficient solubility
during reaction, crystallization or controlled precipitation for isolation
and purity, and reproducible recovery of material for the next
step~\citep{elfaham2011coupling,isidrollobet2019sustainability,kim_2026_oprd_crystallization}.
Solubility is not a background descriptor in this setting. It helps determine
both whether an intermediate can react and whether it can be isolated.


\begin{figure*}[!t]
  \centering
  \includegraphics[width=0.98\linewidth]{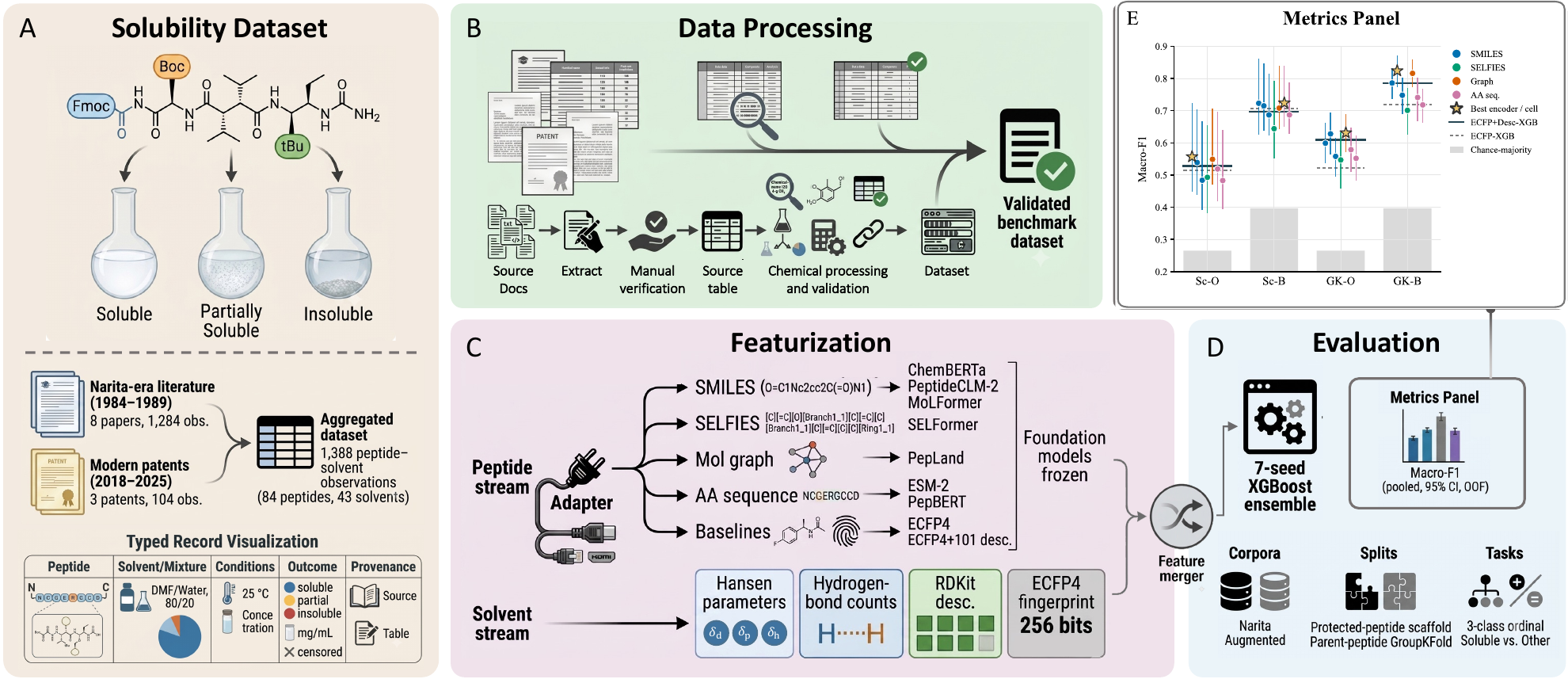}
  \caption{\textbf{Overview of PeptSol.} \textbf{(A)} Dataset: Fully
    specified protected-peptide intermediate records link to a pure or mixed solvent while
    retaining experimental conditions, the reported solubility outcome, and source provenance.
    \textbf{(B)} Data Processing: Literature measurements
    are extracted and manually verified in source tables to produce the benchmark dataset.
    \textbf{(C)} Featurization: Foundation model roster for encoding either complete
    structure or parent amino-acid sequence; chemistry-aware controls use
    ECFP4 and peptide descriptors. Each peptide vector is
    concatenated with the solvent block, with mixture properties averaged
    by the reported component fractions. \textbf{(D)} Evaluation: A fixed five-fold
    cross-validation protocol compares two corpora, two generalization splits,
    and ordinal and binary tasks using a seven-seed XGBoost ensemble. Scores
    are pooled out-of-fold macro-F1 with cluster-bootstrap \num{95}\% confidence
    intervals. \textbf{(E)} Metrics: The augmented-corpus results illustrate the
    representation comparison; \textbf{Sc} and \textbf{GK} denote protected-
    peptide scaffold and parent-peptide GroupKFold splits, while \textbf{O}
    and \textbf{B} denote ordinal and binary tasks. Colors identify input
    representation families, stars mark the best frozen encoder in each cell,
    horizontal rules show the chemistry-aware baselines, and grey bars show
    the chance-majority floor. Table~\ref{tab_leaderboard} reports both
    corpora in full.}
  \label{fig_paper_overview}
\end{figure*}

These outcomes are difficult to infer from the parent peptide sequence alone.
The molecule changes after every coupling, and each intermediate carries a
particular combination of side-chain protecting groups, terminal groups, and
backbone modifications. Noncanonical amino acids further expand the chemical
space available to a route~\citep{behrendt2016fmoc,wang2022therapeutic}.
Protecting groups are necessary for selective synthesis, but they also change
lipophilicity, hydrogen bonding, conformational preference, and crystal
packing. Even a single protecting-group substitution can alter both
solubility and crystallization
propensity~\citep{wohr_1996_pseudoproline,johnson_1993_hmb,kim_2026_oprd_crystallization}.
Sequence-dependent aggregation and solvent effects add another layer, so
trends that hold for one family of intermediates often fail to transfer to
another~\citep{narita_1984_prediction,narita_1988_synthesis,narita_1989_weak}.
Route discovery consequently remains dependent on chemist experience and
small experimental screens.

Pretrained molecular representations offer a way to share information across
sparse experiments. Protein models encode amino-acid sequences, chemical
models encode molecular structures, and peptide-specific models bridge these
settings~\citep{lin2023esm2,chithrananda2020chemberta,ross2022molformer,
feller2026peptideclm2}. Their usefulness for protected-intermediate solubility
must be tested against chemistry-aware features under controlled splits.

The transfer to LPPS is not guaranteed. Protein models operate on amino-acid
alphabets that omit protecting groups, terminal chemistry, and many
noncanonical residues. Atom-level chemical models can encode those
structures, but their pretraining corpora and downstream benchmarks centre on
drug-like molecules, natural proteins, or finished therapeutic peptides rather
than protected synthetic intermediates. More generally, protein transfer
benchmarks and peptide property studies show that learned representations do
not consistently outperform carefully chosen non-neural
features~\citep{rao2019tape,adamczyk2026fingerprints}. Success on bioactivity,
permeability, or bulk molecular property prediction therefore does not
establish that a model captures the solvent-dependent behaviour that governs
LPPS isolation. Until now, the field has lacked a shared dataset and
evaluation protocol for testing that question.

We release \textbf{PeptSol} to make protected-peptide solubility a
measurable foundation-model problem. The benchmark pairs hand-curated
literature measurements with explicit peptide and solvent chemistry, then
compares frozen peptide and chemical encoders against strong
chemistry-aware baselines under generalization tests designed for this
corpus. The goal is not to declare a foundation-model winner, but to determine
what current representations capture and where LPPS-specific learning is
still needed.

\paragraph{Contributions.}
\begin{itemize}
  \item \textbf{Dataset.} We release an open, versioned corpus of
  protected-peptide solubility measurements in pure and mixed organic
  solvents, together with the chemistry tooling needed to rebuild it.
  \item \textbf{Benchmark.} We formulate observed peptide--solvent outcomes as ordinal
  and binary prediction, define a fixed task--split evaluation protocol, and
  compare foundation-model representations against strong fingerprint and
  descriptor baselines.
  \item \textbf{Finding.} Current frozen peptide and chemical foundation
  representations support prediction, but do not decisively outperform the
  fingerprint and descriptor baselines; task and split design materially affect the apparent
  ranking.
\end{itemize}


\section{Related Work}
\label{sec:related}

\paragraph{LPPS prediction.}
Predictive work in peptide synthesis has focused on individual outcomes rather
than the solvent-dependent behaviour of protected LPPS intermediates. Early
LPPS studies related peptide structure and conformation to solubility across
organic solvents, but remained empirical and small in
scope~\citep{narita_1984_prediction,narita_1988_synthesis,narita_1989_weak}.
Recent process work has likewise shown that protecting-group choice can alter
peptide crystallization~\citep{kim_2026_oprd_crystallization}. Data-driven
models have instead concentrated on solid-phase synthesis: predicting difficult
couplings from residue identities, estimating coupling yield from in-line
conductivity, learning fast-flow synthesis outcomes, and identifying
aggregation-prone sequences~\citep{vanwoerkom1991difficult,bagno1997coupling,mohapatra2020fastflow,tamas2026aggregation}.
These studies show that synthesis outcomes are learnable, but do not provide a
shared LPPS benchmark that links each protected intermediate to its solvent.

\paragraph{Foundation models.}
Peptide and chemical foundation models capture complementary parts of an LPPS
intermediate, but neither family was designed for this process chemistry.
Sequence models such as ESM-2 and PeptideBERT learn from amino-acid strings and
cannot directly express protecting groups~\citep{lin2023esm2,guntuboina2023peptidebert}.
PepLand extends peptide representations to molecular graphs and noncanonical
residues~\citep{zhang2025pepland}, while atom-level chemical models such as
ChemBERTa, MoLFormer, SELFormer, and PeptideCLM-2 can encode the complete
protected structure~\citep{chithrananda2020chemberta,ahmad2022chemberta2,ross2022molformer,yuksel2023selformer,feller2026peptideclm2}.
Their evaluations, however, centre on protein structure, bioactivity,
permeability, or general molecular properties rather than solvent-conditioned
synthesis behaviour. Whether these representations transfer to LPPS is
therefore an empirical question.

\paragraph{Peptide benchmarks.}
Existing peptide benchmarks emphasize therapeutic function rather than
manufacturability. Therapeutics Data Commons organizes drug-discovery tasks,
PepBenchmark standardizes peptide property prediction across model families,
CycPeptMPDB measures cyclic-peptide permeability, and CellPPD and CellPPD-Mod
focus on cell penetration~\citep{huang2021tdc,zhang2026pepbenchmark,li2023cycpeptmpdb,gautam2013cellppd,kumar2018cellppdmod}.
None pairs protected intermediates with organic solvents or evaluates the
process outcomes that govern an LPPS route. PeptSol complements these
resources by making protected-intermediate solubility the target of evaluation.

\paragraph{Baselines.}
Classical chemical representations remain essential controls for claims about
peptide foundation models. Fingerprint-based classical models can outperform
substantially more complex models on peptide function
prediction~\citep{rogers2010ecfp,adamczyk2026fingerprints}. Extended-connectivity
fingerprints encode local atom-centred substructures, while physical descriptors
such as Hansen solubility parameters encode an explicit prior about solute--solvent
compatibility~\citep{hansen_2007_hsp,stefanis_2008_hsp_groupcontrib}.
Comparing pretrained encoders against both types of baseline distinguishes
broad representation transfer from signal already available to compact,
chemistry-aware features.


\section{Benchmark Dataset}
\label{sec:methods_dataset}

The released benchmark turns heterogeneous LPPS reports into a consistent set
of peptide--solvent observations. As Figure~\ref{fig_paper_overview}A--B shows,
source measurements are curated into typed records before any task or split
is defined. This separation preserves the reported chemistry while allowing
the same corpus to support multiple evaluation settings.

\paragraph{Corpus.}
The corpus combines a controlled historical series with modern process
chemistry. The historical subset contains \num{1284} records from eight
Narita-era LPPS papers published between \num{1984} and
\num{1989}~\citep{narita_1984_prediction,narita_1984_syntheses,
narita_1984_tertiary,narita_1988_synthesis,narita_1988_hfip,
narita_1989_conformations,narita_1989_weak,narita_helix_1989}. These papers
screen protected intermediates across common organic solvents under a shared
experimental programme. A further \num{104} records come from three modern
process patents~\citep{wo2018187400_stealth,
wo2024077149_lilly,wo2025243217_janssen}, adding
Fmoc-era intermediates and solvent families such as water mixtures, aliphatic
esters and ethers, and alcohols. Table~\ref{tab_dataset_summary} summarizes
both regimes and the full release.


\begin{center}
  \centering
  \small
  \setlength{\tabcolsep}{3.2pt}
  \begin{tabular}{@{}lcrrrr@{}}
    \toprule
    Regime & Years & Src. & Rec. & Pep. & Solv. \\
    \midrule
    Narita literature & 1984--89 & 8 & 1284 & 67 & 25 \\
    Process patents   & 2018--25 & 3 & 104  & 17 & 29 \\
    \midrule
    \textbf{Full release} & 1984--2025 & \textbf{11} & \textbf{1388}
      & \textbf{84} & \textbf{43} \\
    \bottomrule
  \end{tabular}
  \captionof{table}{Composition of PeptSol. Peptide counts denote unique
  parent sequences; counts are unique within each source regime, and some
  solvents occur in both regimes.}
  \label{tab_dataset_summary}
\end{center}

\paragraph{Curation.}
Every released record is checked against its primary source. We transcribed the
Narita tables directly; for patents, a multimodal extraction pipeline proposed
candidate rows that were then verified one by one. The verified source table
retains the protected sequence, solvent, conditions, reported annotation,
provenance, and any quantitative \si{mg/mL} value. A deterministic build then
resolves peptide and solvent names, derives molecular identifiers and
descriptors with RDKit~\citep{landrum_rdkit,weininger1988smiles}, validates the
record schema, and removes exact duplicates. The source table, rather than an
automated extraction output, remains the ground truth.

\paragraph{Record design.}
Each record keeps peptide chemistry, solvent chemistry, and the observed
outcome separate. The peptide object stores the parent sequence, protecting
groups, terminal modifications, and derived molecular structure; the solvent
object stores either a pure solvent or a mixture with component fractions.
Conditions and provenance remain attached to the observation, while the label
stores the reported three-level solubility class and, when available, a
quantitative value with its censoring status. Task-specific thresholds are
therefore defined by the evaluation, not the source schema.


\begin{table*}[t]
  \centering
  \small
  \setlength{\tabcolsep}{8pt}
  \begin{tabular}{@{}llrl@{}}
    \toprule
    Side & Feature block & Dims & Applied to \\
    \midrule
    Peptide & Frozen embedding & \numrange{300}{768} & published encoders \\
            & ECFP4 fingerprint & \num{2048} & both classical baselines \\
            & Explicit descriptors & \num{101} & ECFP+Desc-XGB \\
    \midrule
    Solvent & Hansen parameters & \num{3} & every row \\
            & H-bond counts & \num{2} & every row \\
            & RDKit descriptors & \num{7} & every row \\
            & ECFP4 fingerprint & \num{256} & every row \\
    \bottomrule
  \end{tabular}
  \caption{Feature blocks for one peptide--solvent observation. Published
  encoders use a frozen peptide embedding; the classical baselines use ECFP4
  with or without \num{101} explicit peptide descriptors. Every row receives
  the same \num{268}-d solvent block.}
  \label{tab_design_row}
\end{table*}

\paragraph{Coverage.}
The corpus supports classification over a sparse set of observed
peptide--solvent pairs. Across the full release, \num{28.0}\% of records are
insoluble, \num{6.3}\% are partially soluble, and \num{65.8}\% are soluble;
the corresponding Narita-only proportions differ by less than one percentage
point. The patent records nevertheless broaden the chemistry from \num{67} to
\num{84} unique parent peptide sequences and from \num{25} to \num{43} unique
solvents (Table~\ref{tab_dataset_summary}); these parent sequences correspond
to \num{101} unique fully protected structures. Because the measured pairs do
not form a complete peptide-by-solvent matrix, the split design in
Section~\ref{sec:methods_benchmark} controls which kinds of generalization the
benchmark claims to measure.

Chemical diversity is narrower than the record count suggests: \num{92.5}\%
of observations come from one historical research programme, and the corpus
covers \num{27.3}\% of the \num{101}\,$\times$\,\num{43} protected
structure--solvent pairs. These are
observed combinations, not a randomized screening design
(\techappendix{par:supp_pair_coverage}). Parser exclusions remove 17 of 121
curated patent rows, disproportionately affecting complex modern constructs
(\techappendix{par:supp_growth}).


\section{Methods: Evaluation Framework}
\label{sec:methods_benchmark}

The primary evaluation compares frozen representations while holding the downstream
pipeline fixed. Figure~\ref{fig_paper_overview}C--E traces the full contract
from feature construction to pooled out-of-fold scoring. Within each corpus,
task, and split, all trainable rows use the same solvent representation, supervised
model, model-selection procedure, and uncertainty estimate
(Table~\ref{tab_design_row}). Encoder rows differ in both input information
and pretrained representation; the classical rows replace the embedding with
explicit peptide features.

\paragraph{Tasks.}
The benchmark predicts the reported outcome for an observed peptide--solvent
pair. It is a surrogate for prioritizing solvent screens, not a validated
solvent-ranking or route-selection system. The three-class task preserves the
ordered labels insoluble, partially soluble, and soluble, but trains an
ordinary multiclass classifier without an order-aware loss. The binary task
combines insoluble and partially soluble as negative. In both tasks, the
predicted class is the argmax of the raw ensemble probabilities.

Curated qualitative labels take precedence over quantitative values; the
\SI{1}{mg/mL} and \SI{10}{mg/mL} cutoffs apply only when a qualitative class is
absent, and most numerical fields are lower bounds, not measured values
(\techappendix{par:supp_data_quality}). Narita's staged screen distinguishes
dissolution at room temperature (A), complete or partial dissolution on
heating (B, C), and near-insolubility (D); the canonical mapping pools A and B
as soluble. These are protocol-dependent outcomes, not equilibrium
measurements at one temperature, so we also retain the four source classes
and test A alone as the positive class in Narita-only sensitivity analyses
(\techappendix{par:supp_label_semantics}).

Macro-F1 remains the primary metric. Ordered-label and false-soluble
diagnostics are defined in the
\techappendix{par:supp_diagnostic_definitions}.

\paragraph{Generalization splits.}
Two five-fold splits test different notions of novelty. The scaffold split
keeps records with the same Bemis--Murcko scaffold of the fully protected
peptide in one fold~\citep{bemis_murcko_1996}. Peptide-GroupKFold groups
by parent sequence, ensuring that a peptide never appears in both training and
test data. For fold $i$, fold $i$ is held out for testing, fold
$(i+1)\bmod 5$ is used for validation, and the remaining folds are used for
training. This rotation supplies out-of-fold predictions for every record and
keeps hyperparameter selection off the test fold (seed \num{42}).

We designate peptide-GroupKFold as the primary split and report scaffold
results as secondary. The principal full-corpus endpoint is augmented-corpus
three-class macro-F1 under peptide-GroupKFold; the historical binary headline
is a separate, easier setting. The splits are not equally informative:
Bemis--Murcko grouping yields \num{53} scaffold groups whose largest holds
\num{492} of \num{1388} records (\num{35}\%), whereas parent-sequence
grouping yields \num{84} groups whose largest holds \num{50}. The scaffold
bootstrap is therefore dominated by whether that one group is resampled,
which widens its intervals.

\paragraph{Design rows.}
Each observed peptide--solvent pair becomes one model input. As
Table~\ref{tab_design_row} shows, encoder rows concatenate one frozen peptide
embedding with the same \num{268}-dimensional solvent block. The classical
rows replace the embedding with an ECFP4 fingerprint, with or without explicit
peptide descriptors. The solvent block combines three Hansen parameters, two
hydrogen-bond counts, seven RDKit descriptors, and a \num{256}-bit ECFP4
fingerprint~\citep{rogers2010ecfp,hansen_2007_hsp,
stefanis_2008_hsp_groupcontrib,landrum_rdkit}. For mixtures, component vectors
are averaged by the reported solvent fractions.

\paragraph{Encoders.}
The primary roster spans four representation families without task fine-tuning.
A separate adaptation study compares full encoder fine-tuning with a frozen
encoder and the same neural head on augmented parent-GroupKFold, using three seeds
and validation-only selection; its complete protocol is in the \techappendix{par:supp_adaptation}.
Table~\ref{tab_adapter_roster} lists three SMILES models
(ChemBERTa~\citep{chithrananda2020chemberta,ahmad2022chemberta2},
PeptideCLM-2~\citep{feller2026peptideclm2}, and
MoLFormer~\citep{ross2022molformer}), the SELFIES model
SELFormer~\citep{yuksel2023selformer,krenn2020selfies}, the molecular-graph
model PepLand~\citep{zhang2025pepland}, and the amino-acid sequence models
ESM-2 and PepBERT~\citep{lin2023esm2,du2026pepbert}. Frozen
checkpoints make the comparison a test of representation transfer. Sequence
encoders see the parent amino-acid chain, whereas structure encoders also see
protecting groups and terminal modifications. The comparison therefore does
not isolate architecture or pretraining effects from input information.


\begin{center}
  \centering
  \small
  \setlength{\tabcolsep}{4.5pt}
  \begin{tabular}{@{}llrrr@{}}
    \toprule
    Encoder & Representation & Params & Ctx. & Trunc. \\
    \midrule
    ChemBERTa-77M           & SMILES (atom)   & $\sim$\num{3.7}~M & 512 & \num{6.1}\% \\
    PeptideCLM-2            & SMILES (atom)   & $\sim$\num{32}~M  & 512 & \num{0.0}\% \\
    MoLFormer-XL            & SMILES (atom)   & $\sim$\num{47}~M  & 202 & \num{22.5}\% \\
    \addlinespace
    SELFormer               & SELFIES (atom)  & $\sim$\num{87}~M  & 512 & \num{5.0}\% \\
    \addlinespace
    PepLand                 & molecular graph & $\sim$\num{6.5}~M & --- & --- \\
    \addlinespace
    ESM-2                   & sequence (AA)   & $\sim$\num{150}~M & 1024 & \num{0.0}\% \\
    PepBERT                 & sequence (AA)   & $\sim$\num{5}~M   & 52 & \num{3.9}\% \\
    \bottomrule
  \end{tabular}
  \captionof{table}{Seven frozen encoders spanning four molecular
  representations. Parameter counts are measured from the released
  checkpoints and rounded; ChemBERTa's ``77M'' denotes its pretraining-set
  size. Ctx.\ is the encoder's context limit in tokens and Trunc.\ the share
  of the \num{1388} released records whose tokenized input exceeds it.
  PepLand consumes a molecular graph and has no token limit.}
  \label{tab_adapter_roster}
\end{center}

\paragraph{Baselines.}
Two chemistry-aware baselines test whether pretraining adds signal beyond
established two-dimensional molecular features. ECFP-XGB uses a binary
\num{2048}-bit, radius-2 ECFP4 fingerprint of the fully protected peptide,
which directly records local atom-centred substructures and is a strong control
for peptide prediction~\citep{rogers2010ecfp,adamczyk2026fingerprints}.
ECFP+Desc-XGB adds \num{101} explicit peptide descriptors: chain length,
counts over \num{51} residues, \num{25} protecting groups, and \num{17}
terminal modifications, plus seven RDKit physicochemical descriptors. These
are molecular weight, LogP, H-bond donors and acceptors, TPSA, rotatable bonds,
and aromatic rings. Together, the descriptors expose global composition and
process-relevant modifications that a
hashed local fingerprint may not preserve directly. Both baselines share the
same solvent block and evaluation protocol as the encoder rows; the released
adapter keys are \texttt{morgan\_gbt} and \texttt{informed\_gbt}, respectively.

\paragraph{Training.}
XGBoost provides the same nonlinear tabular probe for sparse fingerprint bits,
feature counts, continuous descriptors, and dense embeddings. All feature rows
feed the same seven-seed ensemble~\citep{chen2016xgboost}. Within each fold,
eight randomized trials select tree depth from \{3, 4, 6, 8\}, learning rate
from \{0.05, 0.1, 0.2\}, tree count from \{100, 200, 400\}, and class
weighting from \{none, balanced, inverse\} by validation macro-F1. The selected
setting is then refit across the seven ensemble seeds.
Paper metrics are computed directly from the raw out-of-fold probabilities;
no calibrator is fit or applied because fitting one on the complete OOF labels
and scoring those same records would leak label information. Temperature is
not included as a feature because the Narita
protocol retested compounds hot only after they failed to dissolve at room
temperature, making temperature a consequence of the observed outcome rather
than an independent predictor.

\paragraph{Uncertainty.}
Every reported value is computed from pooled out-of-fold predictions and paired
with a percentile bootstrap \num{95}\% confidence interval
\citep{efron1993bootstrap}. We draw
\num{1000} cluster-level resamples with replacement using seed \num{0}. The
cluster is the protected-peptide scaffold for scaffold splits and the parent
sequence for peptide-GroupKFold. Pairwise comparisons reuse the same sampled
clusters and compute the metric difference directly; Section~\ref{sec:results}
calls a difference significant only when this interval excludes zero.
The \techappendix{sec:supp_model} gives checkpoint revisions, hyperparameters, split
diagnostics, and paired comparisons.

\section{Results}
\label{sec:results}


\providecommand{\estci}[3]{%
  \shortstack{$#1$\\[-1pt]{\color[HTML]{767676}$[#2,#3]$}}}

\begin{table*}[t]
  \centering
  \small
  \setlength{\tabcolsep}{1.2pt}
  \begin{tabular}{@{}l cccc cccc@{}}
    \toprule
    & \multicolumn{4}{c}{Narita ($n{=}\num{1284}$)}
    & \multicolumn{4}{c}{Augmented ($n{=}\num{1388}$)} \\
    \cmidrule(lr){2-5}\cmidrule(lr){6-9}
    Adapter & Sc-O & Sc-B & GK-O & GK-B & Sc-O & Sc-B & GK-O & GK-B \\
    \midrule
    ChemBERTa-77M           & \estci{.552}{.429}{.742} & \estci{.727}{.645}{.849} & \estci{.561}{.487}{.633} & \estci{.765}{.702}{.815} & \estci{\mathbf{.557}}{.449}{.725} & \estci{\mathit{.723}}{.625}{.862} & \estci{.599}{.538}{.662} & \estci{.786}{.737}{.832} \\
    PeptideCLM-2            & \estci{\mathit{.561}}{.456}{.739} & \estci{\mathbf{.739}}{.651}{.881} & \estci{\mathit{.614}}{.543}{.678} & \estci{\mathbf{.843}}{.788}{.888} & \estci{.539}{.439}{.703} & \estci{.715}{.637}{.846} & \estci{\mathit{.628}}{.564}{.695} & \estci{\mathbf{.824}}{.773}{.871} \\
    MoLFormer-XL & \estci{.495}{.413}{.641} & \estci{.665}{.600}{.795} & \estci{.585}{.513}{.652} & \estci{.745}{.662}{.810} & \estci{.484}{.391}{.668} & \estci{.687}{.623}{.814} & \estci{.558}{.495}{.616} & \estci{.748}{.689}{.803} \\

    SELFormer               & \estci{.512}{.395}{.684} & \estci{.648}{.537}{.819} & \estci{.506}{.435}{.578} & \estci{.675}{.603}{.732} & \estci{.493}{.381}{.655} & \estci{.644}{.551}{.794} & \estci{.547}{.459}{.634} & \estci{.701}{.625}{.771} \\
    PepLand                 & \estci{\mathbf{.583}}{.502}{.741} & \estci{.726}{.659}{.859} & \estci{.586}{.518}{.655} & \estci{.791}{.731}{.848} & \estci{\mathit{.549}}{.470}{.707} & \estci{.708}{.642}{.840} & \estci{\mathbf{.631}}{.571}{.690} & \estci{\mathit{.816}}{.772}{.859} \\
    ESM-2                   & \estci{.521}{.432}{.677} & \estci{\mathit{.731}}{.668}{.838} & \estci{.603}{.529}{.670} & \estci{.797}{.747}{.838} & \estci{.519}{.418}{.698} & \estci{\mathbf{.724}}{.650}{.839} & \estci{.579}{.509}{.648} & \estci{.741}{.668}{.803} \\
    PepBERT                 & \estci{.495}{.423}{.640} & \estci{.703}{.632}{.817} & \estci{.558}{.494}{.625} & \estci{.748}{.688}{.800} & \estci{.483}{.394}{.639} & \estci{.687}{.628}{.789} & \estci{.552}{.482}{.623} & \estci{.718}{.662}{.769} \\
    \midrule
    \multicolumn{9}{@{}l}{\textit{Reference baselines}} \\
    Chance-majority & \estci{.263}{.243}{.293} & \estci{.394}{.364}{.439} & \estci{.263}{.241}{.283} & \estci{.394}{.361}{.425} & \estci{.265}{.246}{.294} & \estci{.397}{.369}{.441} & \estci{.265}{.242}{.284} & \estci{.397}{.364}{.425} \\
    ECFP-XGB         & \estci{.529}{.438}{.669} & \estci{.702}{.612}{.830} & \estci{.521}{.455}{.588} & \estci{.700}{.625}{.768} & \estci{.515}{.422}{.653} & \estci{.707}{.615}{.840} & \estci{.521}{.448}{.593} & \estci{.718}{.647}{.781} \\
    ECFP+Desc-XGB    & \estci{.527}{.397}{.731} & \estci{.692}{.569}{.862} & \estci{\mathbf{.627}}{.557}{.698} & \estci{\mathit{.812}}{.752}{.863} & \estci{.528}{.408}{.721} & \estci{.697}{.586}{.859} & \estci{.609}{.525}{.687} & \estci{.785}{.724}{.838} \\
    \addlinespace
    \multicolumn{9}{@{}l}{\textit{Peptide-free and degraded-peptide controls}} \\
    Solvent prior & \estci{.372}{.344}{.419} & \estci{.591}{.537}{.683} & \estci{.382}{.354}{.409} & \estci{.607}{.564}{.652} & \estci{.370}{.349}{.413} & \estci{.578}{.537}{.655} & \estci{.362}{.334}{.389} & \estci{.573}{.528}{.619} \\

    Solvent block only   & \estci{.411}{.373}{.467} & \estci{.637}{.605}{.692} & \estci{.421}{.372}{.460} & \estci{.620}{.581}{.655} & \estci{.386}{.353}{.434} & \estci{.633}{.601}{.683} & \estci{.380}{.336}{.422} & \estci{.631}{.586}{.672} \\
    Solvent\,+\,length   & \estci{.428}{.366}{.537} & \estci{.595}{.534}{.716} & \estci{.469}{.394}{.535} & \estci{.641}{.551}{.719} & \estci{.409}{.353}{.511} & \estci{.583}{.520}{.676} & \estci{.453}{.397}{.516} & \estci{.614}{.539}{.682} \\
    Shuffled peptide     & \estci{.377}{.347}{.399} & \estci{.572}{.533}{.598} & \estci{.375}{.346}{.405} & \estci{.560}{.522}{.600} & \estci{.384}{.364}{.417} & \estci{.555}{.532}{.599} & \estci{.373}{.345}{.404} & \estci{.562}{.527}{.597} \\
    \bottomrule
  \end{tabular}
  \caption{Pooled out-of-fold macro-F1 with \num{95}\% cluster-bootstrap confidence
  intervals across corpora, splits, and tasks. Bold and italic mark the best
  and second-best scores in each column.
  \textbf{Sc} = scaffold split, \textbf{GK} = peptide-GroupKFold,
  \textbf{O} = ordinal, and \textbf{B} = binary.
  Controls isolate the peptide contribution under the identical folds, head
  and bootstrap: \emph{solvent prior} predicts each record from the
  training-fold class distribution of its solvent, with no learning and no
  peptide input; \emph{solvent block only} and \emph{solvent\,+\,length}
  give the head the \num{268}-d solvent block alone and with the residue
  count appended; \emph{shuffled peptide} permutes the PeptideCLM-2 MLM-base
  block across records, leaving its dimensionality intact but destroying the
  peptide--label association.}
  \label{tab_leaderboard}
\end{table*}

\paragraph{Overall performance.}
The benchmark is learnable, but no frozen encoder consistently improves on
explicit chemistry. All encoder-plus-solvent pipelines exceed the
majority-class floor (Table~\ref{tab_leaderboard}). PeptideCLM-2 leads four of
the eight encoder comparisons, PepLand two, and ChemBERTa and ESM-2 one each.
The historical peptide-GroupKFold binary headline is \num{0.843};
ECFP+Desc-XGB leads the corresponding three-class configuration. No encoder
winner has a paired cluster-bootstrap interval excluding zero relative to
ECFP+Desc-XGB, although PeptideCLM-2 has positive point differences in seven
of eight cells. Across all \num{56} encoder--baseline comparisons, \num{9}
intervals exclude zero, all negative and belonging to SELFormer or PepBERT.
The remaining comparisons are unresolved, not evidence of equivalence.

\paragraph{Errors relevant to screening.}
Macro-F1 conceals weak recovery of partial solubility. On Narita
peptide-GroupKFold, ECFP+Desc-XGB recalls \num{23.2}\% of partial observations
and PeptideCLM-2 recalls \num{14.6}\%. Their ordered-label MAEs are
\num{0.328} and \num{0.297} class steps, respectively: macro-F1 and error
severity need not rank models identically. In the headline binary cell,
PeptideCLM-2 predicts soluble for \num{24.3}\% of truly non-soluble
observations. These errors account for \num{12.5}\% of its soluble
predictions. Candidate solvents therefore require experimental confirmation;
the \techappendix{sec:supp_reviewer_diagnostics} reports classwise confusion matrices.

\paragraph{Peptide information and explicit descriptors.}
Solvent information explains a substantial part of prediction performance.
On Narita peptide-GroupKFold binary prediction, the ladder is majority class
\num{0.394}, training-fold solvent prior \num{0.607}, learned solvent block
\num{0.620}, solvent plus residue count \num{0.641}, and peptide plus solvent
\num{0.817}. This control uses PeptideCLM-2 MLM-base, whereas the headline
uses hybrid-small. Permuting the peptide block reduces the control score to
\num{0.560}, supporting a contribution from peptide identity, although a
single permutation cannot rule out every capacity or optimization explanation.
Adding the \num{101}-dimensional explicit peptide descriptor block to each
encoder gives a median change of \num{-0.001} over \num{56} combinations,
with \num{25} positive changes. These descriptive deltas do not establish
feature redundancy; paired difference intervals are needed to resolve small
gains. Sequence encoders also lack protecting-group and terminal information,
so the shared head does not make their inputs equivalent to structure encoders.

\paragraph{Controlled adaptation.}
With a matched neural head on augmented parent-GroupKFold, full hybrid-small
fine-tuning changes macro-F1 from \num{0.635} to \num{0.650} for three classes
and \num{0.852} to \num{0.859} for binary prediction. Paired \num{95}\%
intervals for the gains are $[-0.011,0.045]$ and $[-0.016,0.029]$;
neither resolves an adaptation benefit. Both neural binary pipelines exceed
the archived ECFP+Desc-XGB reference in paired comparisons, but differ from it
in head, optimization, and ensemble size. This is pipeline-level evidence,
not an isolated fine-tuning effect (\techappendix{par:supp_adaptation}).

\paragraph{Input length.}
Tokenization and context limits qualify the representation comparison.
MoLFormer-XL's \num{202}-token window truncates \num{22.5}\% of the augmented
corpus, compared with \num{6.1}\% for ChemBERTa and none for PeptideCLM-2 or
ESM-2. In companion runs, scoring only the historical observations that fit
this window raises MoLFormer-XL from \num{0.753} to \num{0.801}, but the
subset also changes peptide composition and class balance, so it does not
isolate truncation causally (\techappendix{par:supp_truncation}). Context limits should be
reported alongside encoder rankings.

\paragraph{Transfer to an unseen source.}
Training on Narita and testing on the \num{104} patent records lowers every
learned-model point estimate relative to its companion in-distribution run,
with median decreases of \num{0.161} for ordinal and \num{0.152} for binary
macro-F1. The structure encoders score \num{0.609}--\num{0.640} on binary
transfer versus \num{0.586} for ECFP+Desc-XGB, but every paired difference
interval includes zero. ESM-2 and PepBERT instead score \num{0.381} and
\num{0.416}, respectively, against a majority floor of \num{0.425}.
These patterns are compatible with missing modification information in
sequence-only inputs, but do not establish that mechanism. Only \num{17}
parent-sequence clusters support this source comparison. The \techappendix{par:supp_cross_source} reports the intervals and companion reference runs; its PeptideCLM-2 transfer
model is MLM-base, not the headline hybrid-small checkpoint.

\paragraph{Transfer to unseen solvents.}
Holding out whole solvents on the pure-solvent records tests whether the
solvent features extrapolate. Encoders reach binary macro-F1 of
\num{0.80}--\num{0.83}, but the same models without solvent features reach
\num{0.78}--\num{0.81}, and no encoder's paired interval excludes zero. The
solvent features alone score \num{0.46}--\num{0.48} against a majority floor
of \num{0.39}. Peptides are not held out in this split, so nearly every test
peptide was seen in training in other solvents; the scores reflect solubility
that is correlated across solvents for a given peptide, not extrapolation to
a new solvent (\techappendix{par:supp_solvent_holdout}).

\paragraph{Label and split sensitivity.}
The source-label sensitivity analysis distinguishes complete dissolution
under the staged protocol from dissolution at room temperature. Four-class
A/B/C/D and A-only binary results, together with matched canonical reruns,
retain the same leading models: ECFP+Desc-XGB for three and four classes,
and PeptideCLM-2-small for both binary targets. Its A-only advantage over
ECFP+Desc-XGB is \num{0.029}, with a paired \num{95}\% interval of
$[-0.004,0.064]$. These targets answer different questions, so score
magnitudes are not directly comparable; full results are in the \techappendix{par:supp_label_reruns}. Likewise, peptide-GroupKFold tests new parent sequences,
whereas scaffold splitting groups chemically related protected structures and
can create large, imbalanced test clusters. Task, protocol, and novelty
criterion all shape how scores should be read.

\section{Discussion}
\label{sec:discussion}

\paragraph{Benchmark contribution.}
PeptSol provides a shared evaluation framework for protected-peptide
solubility, a problem that LPPS development still addresses largely through
empirical screening. The dataset is the curated collection of observations;
the benchmark adds tasks, splits, baselines, and scoring rules. Its value does
not depend on a foundation model winning. Strong chemistry baselines establish
the reference that future representation or adaptation methods must improve
upon, while fixed evaluation rules make those comparisons reproducible.

\paragraph{Representation and adaptation.}
The results support frozen-encoder prediction but do not establish a
consistent advantage over explicit chemistry. Structure encoders tend to be
stronger than sequence-only encoders, yet input information, architecture,
tokenization, and pretraining are confounded. Domain mismatch is plausible,
but protected peptides are not absent from pretraining: our bounded audit
found exact matches for \num{15} of \num{101} structures in released
PeptideCLM-2 training data. Structural exposure is not evidence of exposure
to these solubility labels. Other corpora and alternative molecular encodings
remain incompletely audited. The controlled hybrid-small study does not resolve
a fine-tuning gain over its frozen neural control; the binary advantage over
the chemistry baseline cannot be attributed to encoder adaptation.
Continual pretraining on synthetic protected
peptides~\citep{gururangan2020dapt} likewise gave no consistent gain over the
published checkpoints (\techappendix{sec:supp_cpt}). Peptide--solvent objectives
remain untested.

\paragraph{From prediction to solvent screening.}
Per-pair classification is a first-stage screening surrogate. It does not
establish that a model ranks all candidate solvents for a new intermediate,
and unmeasured pairs cannot be treated as negative outcomes. A practical
recommendation study needs prospectively measured solvent panels, ranking
endpoints, and constraints on reaction compatibility, safety, and recovery.
Solubility alone does not measure coupling yield, crystallization, purity,
or isolation efficiency. Fraction-weighted mixture features also omit
nonlinear interactions between components.

\paragraph{Limits of the evidence.}
Most records come from one historical research programme. Public reports are
a selected sample, source protocols are heterogeneous, parser exclusions
selectively remove complex modern chemistry, and experimental replicates are
unavailable. The partially-soluble class is small; quantitative lower bounds
are not exact measurements. Neither within-corpus split establishes
cross-laboratory or temporal generalization, and the source-held-out test has
only \num{17} parent clusters. The solvent-held-out test shows no resolved
extrapolation to new solvents. No split controls train--test similarity beyond exact
parent or scaffold identity, and no explicit peptide--solvent interaction
architecture is tested.
Bootstrap intervals describe sampling uncertainty in the curated observations,
not uncertainty in source selection, harmonization, or reproducibility.
Human-verified expansion can add evidence, but our bounded source screen does
not support a large-scale growth forecast. Independent laboratory panels and
broader adaptation studies are needed before treating these models as
validated tools for route development.


\section{Conclusion}
\label{sec:conclusion}

PeptSol turns protected-peptide organic-solvent solubility into an open,
reproducible benchmark and shows that current frozen foundation-model
representations contain useful signal without consistently surpassing strong
chemistry-aware baselines. The rebuildable dataset, chemistry tooling, and
evaluation protocol expose how task and split design shape apparent progress.
Two directions follow. The corpus can grow through human-verified
extraction from papers and patents, with every record linked to its source.
Fine-tuning gave no resolved gain, while continual pretraining gave no
consistent gain. These results motivate adaptation objectives that couple
peptide and solvent.
\extendednote

\section*{Generative AI Disclosure}
Generative AI assisted editing, software development, experiments, and artifact
review. The authors verified the text, citations, code, and results and take
full responsibility.

\bibliography{bibliography}

\clearpage
\onecolumn
\raggedbottom
\phantomsection
\begin{center}
  {\LARGE\bfseries Technical Appendix\par}
\end{center}
\vspace{0.8em}

\noindent
This technical appendix provides the reproducibility and diagnostic material
supporting PeptSol. It documents data provenance and curation, corpus coverage,
frozen-encoder checkpoints, predictive features, split construction, model
selection, scoring and uncertainty, seeds, and compute. All analyses use the released public corpus of \num{1388}
protected-peptide solubility measurements (\num{1284} Narita literature
records and \num{104} process-patent records). Extended results report the
complete seven-encoder and three-baseline evaluation grid from raw
out-of-fold predictions, group-aware confidence intervals, baseline accuracy,
and paired comparisons against the strongest chemistry-aware baseline. They
also report the analyses summarized in the main paper: feature-block
ablations, descriptor augmentation, input-length effects, historical-to-patent
transfer, a solvent-held-out test, source-label sensitivity, classwise and
ordered-error diagnostics,
a bounded pretraining-overlap audit, controlled encoder fine-tuning, and a
continual-pretraining study on synthetic protected peptides.
Table~\ref{tab_leaderboard} is the main leaderboard, cited below as main Table~4.

\section*{Contents}
\appendixtocentry{A}{Data Extraction and Curation}{sec:supp_extraction}
\appendixtocsubentry{Provenance regimes}{par:supp_provenance}
\appendixtocsubentry{Curated ground-truth schema}{par:supp_schema}
\appendixtocsubentry{Deterministic build}{par:supp_build}
\appendixtocsubentry{Non-canonical residues}{par:supp_noncanonical}
\appendixtocentry{B}{Dataset Summary Statistics}{sec:supp_dataset_stats}
\appendixtocsubentry{Composition}{par:supp_composition}
\appendixtocsubentry{Label distribution}{par:supp_labels}
\appendixtocsubentry{Solvent-family coverage}{par:supp_solvents}
\appendixtocsubentry{Peptide--solvent pair coverage}{par:supp_pair_coverage}
\appendixtocsubentry{Label conflicts, censoring, and schema fields}{par:supp_data_quality}
\appendixtocsubentry{Exclusions and expansion scope}{par:supp_growth}
\appendixtocentry{C}{Foundation-Model Adapter Considerations}{sec:supp_adapters}
\appendixtocsubentry{Frozen-encoder contract}{par:supp_frozen}
\appendixtocsubentry{Representation asymmetry}{par:supp_asymmetry}
\appendixtocsubentry{Per-encoder configuration}{par:supp_encoder_config}
\appendixtocsubentry{Input length and truncation}{par:supp_truncation}
\appendixtocentry{D}{Predictive-Model Specifics}{sec:supp_model}
\appendixtocsubentry{Design row}{par:supp_design_row}
\appendixtocsubentry{Splits}{par:supp_splits}
\appendixtocsubentry{Ensemble and per-fold model selection}{par:supp_ensemble}
\appendixtocsubentry{Scoring}{par:supp_scoring}
\appendixtocsubentry{Uncertainty}{par:supp_uncertainty}
\appendixtocsubentry{Reproducibility and compute}{par:supp_artifacts}
\appendixtocentry{E}{Extended Results}{sec:supp_extended_results}
\appendixtocsubentry{Performance overview}{par:supp_overview}
\appendixtocsubentry{Reference floors}{par:supp_floors}
\appendixtocsubentry{Baseline accuracy companion}{par:supp_baseline_accuracy}
\appendixtocsubentry{Paired comparisons}{par:supp_paired}
\appendixtocsubentry{Feature-block ablations}{par:supp_feature_ablations}
\appendixtocsubentry{Encoder descriptor augmentation}{par:supp_encoder_descriptors}
\appendixtocsubentry{Cross-source transfer}{par:supp_cross_source}
\appendixtocsubentry{Held-out solvents}{par:supp_solvent_holdout}
\appendixtocsubentry{Mixture-solvent stratification}{par:supp_followup_audit}
\appendixtocentry{F}{Label Sensitivity and Error Diagnostics}{sec:supp_reviewer_diagnostics}
\appendixtocsubentry{Source-label semantics}{par:supp_label_semantics}
\appendixtocsubentry{Patent annotations}{par:supp_patent_labels}
\appendixtocsubentry{Curation annotations}{par:supp_curation_notes}
\appendixtocsubentry{Matched reruns}{par:supp_label_reruns}
\appendixtocsubentry{Diagnostic definitions}{par:supp_diagnostic_definitions}
\appendixtocsubentry{Diagnostic tables}{par:supp_diagnostic_tables}
\appendixtocsubentry{Where errors concentrate}{par:supp_error_strata}
\appendixtocentry{G}{Pretraining Overlap and Adaptation}{sec:supp_overlap_scope}
\appendixtocsubentry{Bounded pretraining audit}{par:supp_overlap}
\appendixtocsubentry{Descriptive overlap stratification}{par:supp_overlap_strata}
\appendixtocsubentry{Controlled adaptation protocol}{par:supp_adaptation}
\appendixtocentry{H}{Continual Pretraining on Synthetic Protected Peptides}{sec:supp_cpt}
\appendixtocsubentry{Corpus construction}{par:supp_cpt_corpus}
\appendixtocsubentry{Objective expansion}{par:supp_cpt_objectives}
\appendixtocsubentry{Training matrix}{par:supp_cpt_training}
\appendixtocsubentry{Downstream comparison}{par:supp_cpt_results}
\appendixtocsubentry{A split-dependent solvent slice}{par:supp_cpt_protic}
\appendixtocsubentry{Interpretation and limits}{par:supp_cpt_limits}

\bigskip
\appendix

\appendixsection{Data Extraction and Curation}{sec:supp_extraction}

\appendixparagraph{Provenance regimes.}{par:supp_provenance}
The corpus combines two provenance regimes.
The Narita subset is transcribed directly from the published tables of eight
liquid-phase peptide synthesis (LPPS) papers (\numrange{1984}{1989}). The modern
subset is drawn from three process patents (\numrange{2018}{2025}): assignees
Stealth (WO2018187400), Lilly (WO2024077149), and Janssen (WO2025243217).
For the patents, a multimodal extraction pass proposed candidate rows that were
then verified against the source table one at a time; the verified source table,
not the automated proposal, is the ground truth.

Table~\ref{tab_supp_source_accounting} accounts for every curated row by
source. All \num{17} exclusions are parser failures described below; no
Narita observation was excluded.

\begin{table}[htbp]
  \centering
  \scriptsize
  \setlength{\tabcolsep}{4pt}
  \caption{Source-level accounting from curated CSV rows to released records.}
  \label{tab_supp_source_accounting}
  \begin{tabular}{@{}llrrr@{}}
    \toprule
    Source key & Regime & Curated & Released & Excl. \\
    \midrule
    \texttt{narita\_1984\_prediction}    & literature & 144 & 144 & 0 \\
    \texttt{narita\_1984\_syntheses}     & literature & 272 & 272 & 0 \\
    \texttt{narita\_1984\_tertiary}      & literature & 195 & 195 & 0 \\
    \texttt{narita\_1988\_hfip}          & literature & 225 & 225 & 0 \\
    \texttt{narita\_1988\_synthesis}     & literature & 170 & 170 & 0 \\
    \texttt{narita\_1989\_conformations}& literature & 132 & 132 & 0 \\
    \texttt{narita\_1989\_weak}          & literature &  66 &  66 & 0 \\
    \texttt{narita\_helix\_1989}         & literature &  80 &  80 & 0 \\
    \texttt{WO2018187400\_Stealth\_2018} & patent     &  20 &  20 & 0 \\
    \texttt{WO2024077149\_Lilly\_2024}   & patent     &  80 &  76 & 4 \\
    \texttt{WO2025243217\_Janssen\_2025} & patent     &  21 &   8 & 13 \\
    \midrule
    \textbf{Total}                         &            & \textbf{1405}
      & \textbf{1388} & \textbf{17} \\
    \bottomrule
  \end{tabular}
\end{table}

\appendixparagraph{Curated ground-truth schema.}{par:supp_schema}
All records enter the pipeline through a single \num{13}-column hand-curated CSV
layout (Table~\ref{tab_supp_gt_columns}). Curation is deliberately
conservative: the importer calls no language model at build time and does
\emph{not} re-apply any per-source label convention on top of the curated cells
--- the values transcribed into the CSV are authoritative.

\begin{table}[htbp]
  \centering
  \scriptsize
  \setlength{\tabcolsep}{2pt}
  \caption{Hand-curated ground-truth CSV columns consumed by
  \texttt{import\_ground\_truth.py}. One row is one reported
  peptide--solvent observation.}
  \label{tab_supp_gt_columns}
  \begin{tabular}{ll}
    \toprule
    Column & Role \\
    \midrule
    \texttt{source\_id}              & citation / patent key \\
    \texttt{table\_ref}              & table or page locator (provenance) \\
    \texttt{peptide\_idx}            & within-source peptide index \\
    \texttt{protected\_sequence}     & fully protected sequence string \\
    \texttt{n\_residues\_declared}   & reported chain length \\
    \texttt{solvent\_name}           & pure solvent or mixture spec \\
    \texttt{temperature\_c}          & reported temperature \\
    \texttt{concentration\_mg\_per\_ml} & reported test concentration \\
    \texttt{raw\_label}              & verbatim source annotation \\
    \texttt{solubility\_class}       & harmonized 3-level class \\
    \texttt{quantitative\_mg\_per\_ml} & numeric solubility, if reported \\
    \texttt{is\_lower\_bound}        & censoring flag ($\geq$) \\
    \texttt{notes}                   & free-text curation note \\
    \bottomrule
  \end{tabular}
\end{table}

\appendixparagraph{Deterministic build.}{par:supp_build}
Two scripts turn the curated CSVs into the released dataset.
\texttt{import\_ground\_truth.py} parses each row's protected sequence and
solvent, attaches labels, conditions, and provenance, and emits one
\texttt{SolubilityRecord} JSONL per source.
\texttt{build\_dataset.py} then resolves peptide and solvent identifiers,
derives molecular structure and descriptors with RDKit~\citep{landrum_rdkit}, validates every record
against the schema, and removes exact duplicates by \texttt{record\_id}.

\appendixparagraph{Non-canonical residues.}{par:supp_noncanonical}
Protecting groups, terminal modifications, and schema-supported non-canonical
residues are preserved for atom-level representations through the constructed
SMILES or molecular graph. The curated source CSVs contain \num{1405}
observations. The released schema-supported subset contains \num{1388} records
from \num{11} sources; the clean import reports \texttt{skipped=0} and
\texttt{parse\_failed=17}. The excluded observations have protected-sequence
syntax that the chemistry parser does not support: four Lilly rows containing
\texttt{dnp} and thirteen Janssen rows containing constructs such as
\texttt{7Me}, \texttt{2-Boc-ea}, or \texttt{Pen*}. Thus \num{1388} denotes the
released, parser-supported benchmark rather than every curated CSV row.
For sequence encoders, canonical substitution also loses chemical information.
ESM-2 and PepBERT share the mapping Aib$\to$A (\num{99} records,
\num{211} occurrences), Sarc$\to$G (three records), Pen$\to$C (two),
2Nal$\to$F (two), and 3Pal$\to$F (three). Only the unlisted bAla maps to X
in this corpus (\num{72} records, \num{396} occurrences). Thus these
noncanonical residues are not all mapped to X. No extended-vocabulary
experiment is included.

\appendixsection{Dataset Summary Statistics}{sec:supp_dataset_stats}

\appendixparagraph{Composition.}{par:supp_composition}
Table~\ref{tab_supp_composition} restates the corpus composition (main-text
Table~1) for a self-contained technical appendix. Peptide counts denote unique
parent sequences. Peptide and solvent counts are unique \emph{within} each
regime, so they need not sum across regimes when chemistry overlaps.
The \num{84} parent sequences correspond to \num{101} unique fully protected
structures in the full release.

\begin{table}[htbp]
  \centering
  \small
  \setlength{\tabcolsep}{3.2pt}
  \caption{Corpus composition. Rec.\ = records, Pep.\ = unique parent
  sequences, Solv.\ = unique solvents, Src.\ = distinct sources.}
  \label{tab_supp_composition}
  \begin{tabular}{@{}lcrrrr@{}}
    \toprule
    Regime & Years & Src. & Rec. & Pep. & Solv. \\
    \midrule
    Narita literature     & 1984--89 & 8  & 1284 & 67 & 25 \\
    Process patents       & 2018--25 & 3  & 104  & 17 & 29 \\
    \midrule
    \textbf{Full release} & 1984--2025 & \textbf{11} & \textbf{1388}
      & \textbf{84} & \textbf{43} \\
    \bottomrule
  \end{tabular}
\end{table}

\appendixparagraph{Label distribution.}{par:supp_labels}
Across the full release the reported classes are
\num{28.0}\% insoluble, \num{6.3}\% partially soluble, and \num{65.8}\% soluble;
the Narita-only proportions differ by under one percentage point.
\begin{table}[htbp]
  \centering
  \small
  \caption{Class balance by corpus, counted from the released JSONL.}
  \label{tab_supp_classbalance}
  \begin{tabular}{@{}lrrr@{}}
    \toprule
    Corpus & Insoluble & Partially sol. & Soluble \\
    \midrule
    Narita (\num{1284})     & 366 & 82 & 836 \\
    Augmented (\num{1388})  & 388 & 87 & 913 \\
    \bottomrule
  \end{tabular}
\end{table}

\appendixparagraph{Solvent-family coverage.}{par:supp_solvents}
Observations span seven organic solvent families, a small aqueous-mixture
group, and four aqueous records introduced by the patents.
Table~\ref{tab_supp_solvent_families} gives exact per-family record counts.

\begin{table}[htbp]
  \centering
  \small
  \setlength{\tabcolsep}{6pt}
  \caption{Records per solvent family in the released corpora.}
  \label{tab_supp_solvent_families}
  \begin{tabular}{@{}lrr@{}}
    \toprule
    Solvent family & Narita & Augmented \\
    \midrule
    Polar aprotic & 454 & 480 \\
    Other         & 264 & 265 \\
    Protic        & 208 & 237 \\
    Chlorinated   & 159 & 160 \\
    Ester         &  77 &  88 \\
    Ether         &  72 &  91 \\
    Aromatic      &  50 &  55 \\
    Aqueous mixture & 0 &   8 \\
    Aqueous       &   0 &   4 \\
    \midrule
    Total         & 1284 & 1388 \\
    \bottomrule
  \end{tabular}
\end{table}

\begin{figure}[htbp]
  \centering
  \includegraphics[width=\linewidth]{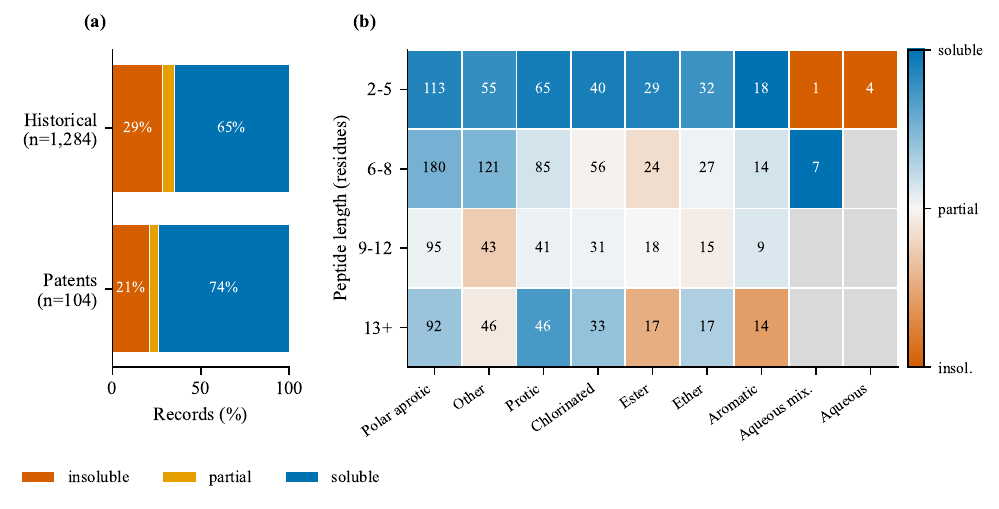}
  \caption{Coverage of the released benchmark. (a) Ordinal-label composition
  by provenance regime. (b) Coverage across peptide length and solvent family.
  Each cell is annotated with its record count; color encodes the mean ordinal
  label (insoluble $=-1$, partially soluble $=0$, soluble $=+1$), and gray
  denotes an unobserved combination. Counts sum to \num{1388}.}
  \label{fig:supp_dataset_coverage}
\end{figure}
\FloatBarrier

\appendixparagraph{Peptide--solvent pair coverage.}{par:supp_pair_coverage}
The measured pairs do not form a complete peptide-by-solvent matrix. With
mixture component identities collapsed across ratios, the corpus contains
\num{1184} distinct protected structure--solvent pairs out of
\num{101}\,$\times$\,\num{43}, or \num{27.3}\% coverage. Retaining mixture
fractions gives \num{46} solvent conditions and \num{1212} pairs, or
\num{26.1}\% coverage. These counts describe observed combinations, not a
randomized screening design. The augmented peptide-GroupKFold training
partitions contain \num{32}--\num{42} of the \num{43} component-defined
solvents, so some test solvents are absent from the corresponding training
fold. That novelty is incidental; the dedicated solvent-held-out test is in
Section~\ref{par:supp_solvent_holdout}.

\appendixparagraph{Label conflicts, censoring, and schema fields.}{par:supp_data_quality}
Eleven structure--solvent-component pairs have conflicting qualitative
classes when mixture fractions are ignored; nine pairs comprising \num{21}
records remain with fraction-aware identities. Seven pairs still conflict
when recorded temperature is also matched. Records retain their source labels
and provenance; deduplication uses record identity, not label consensus.
There is no conflict-specific weighting or reconciliation experiment.

Table~\ref{tab_supp_censoring} separates the lower-bound flag from the
numeric field. All \num{836} Narita A and B records carry the protocol's
nominal \SI{10}{mg/mL} loading as a lower bound, because the source
establishes only that the peptide dissolved at that loading; these are
protocol-derived bounds, not measurements. The patents contribute the
remaining \num{87} numeric annotations, \num{61} of which are also lower
bounds, and four lower-bound flags without a value. Only \num{26} records
therefore carry an uncensored numeric value, and the \num{923} numeric fields
are not \num{923} independent measured solubilities. Every released record
carries a qualitative class, so the numerical fallback thresholds are never
evaluated, and neither task reads the numeric field or the flag. Censoring
therefore cannot shift a reported macro-F1, and the same counts are why no
censored-regression task is reported. Every benchmark record has
\texttt{is\_fictional=false}; this field distinguishes synthetic test fixtures.

\begin{center}
\small
\begin{tabular}{@{}lrrrrr@{}}
\toprule
Regime & Records & Lower-bound flag & Numeric field & Both & Flag without value \\
\midrule
Narita literature & 1284 & 836 & 836 & 836 & 0 \\
Process patents   &  104 &  65 &  87 &  61 & 4 \\
\midrule
Full release      & 1388 & 901 & 923 & 897 & 4 \\
\bottomrule
\end{tabular}
\captionof{table}{Lower-bound flags and numeric \si{mg/mL} fields in the
release. ``Both'' counts records that carry a numeric value flagged as a
lower bound.}
\label{tab_supp_censoring}
\end{center}

\appendixparagraph{Exclusions and expansion scope.}{par:supp_growth}
The exclusion rate is concentrated in the modern chemistry: \num{17} of
\num{121} curated patent observations are omitted, including \num{13} of
\num{21} Janssen rows and \num{4} of \num{80} Lilly rows. Rebuilding these
two source tables reproduces the counts in
Table~\ref{tab_supp_source_accounting}. These are selective exclusions of
unsupported constructs, not a random sample of missing data, and reduce the
representation of chemically complex modern intermediates.

A bounded expansion triage inspected \num{20} additional patent publications
from two existing prospecting queues and \num{10} distinct journal candidates
or references. Patent publications were deduplicated by publication ID,
ordered by the existing relevance score and then publication ID, and frozen
before full-text retrieval. Eighteen full texts were retrieved; two were
unavailable. Titles, abstracts, and solubility-related passages were screened
for explicit outcomes on identified protected peptides. This was a targeted
keyword triage, not exhaustive curation or a family-deduplicated systematic
review. No additional benchmark-ready record was verified. The journal
screen had mixed access depth and likewise does not estimate population yield.
Generic synthesis-solvent mentions, reagent solubility, and therapeutic
formulation results were not counted as new peptide observations.

Targeted follow-up nevertheless identified concrete leads. Lonza's
EP1987052B1, corresponding to WO2007090496, reports six named pure-solvent
outcomes for one protected GLP-1 fragment in Example~2, paragraph~[0042].
Complete protecting-group assignment and parser eligibility still require
curation, so these are six candidate observations, not six additions
\citep{lonza_glp1_2011}. A separate study characterizes five protected
KYF-derived sequences in dichloromethane, but its gelation endpoint cannot be
silently relabeled as an equilibrium solubility measurement
\citep{fitzsimons2025gelation}. These leads illustrate why new rows and new
chemical diversity must be counted separately. The evidence supports
incremental, human-verified expansion; it does not support a numerical forecast
of thousands of additional records. Prospective panels spanning independent
laboratories, modern protecting groups, and matched solvent conditions remain
the more direct route to stronger generalization claims.

\appendixsection{Foundation-Model Adapter Considerations}{sec:supp_adapters}

\appendixparagraph{Frozen-encoder contract.}{par:supp_frozen}
In the primary representation comparison, every encoder is used strictly as a
frozen embedder: no task fine-tuning, weights
loaded from a local offline cache, the module placed in \texttt{eval()} mode, and
the forward pass run under \texttt{torch.inference\_mode()}. Each adapter
implements a common \texttt{ModelAdapter} protocol exposing
\texttt{embed(records)}, and per-(adapter, split) embeddings are cached to
Parquet keyed by \texttt{record\_id} so repeated runs never re-embed.

\appendixparagraph{Representation asymmetry.}{par:supp_asymmetry}
The roster deliberately mixes input representations, and this creates an
important interpretive asymmetry. The SMILES, SELFIES, and molecular-graph
encoders see the \emph{fully protected} structure --- protecting groups, terminal
chemistry, and non-canonical residues are all present in their input. The
amino-acid--sequence encoders (ESM-2, PepBERT) see only the parent sequence.
Their shared fixed substitution table maps listed non-canonical residues to a
canonical analogue and maps every unlisted residue to \texttt{X}; protecting and
terminal groups have no sequence token. In the reported runs, $\beta$-alanine
was unlisted and therefore mapped to \texttt{X}. The released corpus contains
\num{396} $\beta$-alanine residue occurrences. Sequence encoders consequently
operate on strictly less chemical information than atom-level encoders.

\appendixparagraph{Per-encoder configuration.}{par:supp_encoder_config}
Table~\ref{tab_supp_adapters} lists the exact checkpoint, input representation,
tokenizer truncation length, token-pooling strategy, and embedding width for
each of the seven encoders. All adapters default to mean pooling over content
tokens (a CLS-token option exists but was not the reported setting).
The corresponding model papers are cited in the main text and
here~\citep{chithrananda2020chemberta,feller2026peptideclm2,
ross2022molformer,yuksel2023selformer,zhang2025pepland,lin2023esm2,
du2026pepbert}.

\begin{table}[htbp]
  \centering
  \footnotesize
  \setlength{\tabcolsep}{5pt}
  \caption{Frozen-encoder adapter configuration. ``Pool'' is the reported
  default; token models average content tokens and PepLand averages graph nodes.
  Dims are the width of the peptide embedding before the solvent block is
  concatenated.}
  \label{tab_supp_adapters}
  \begin{tabular}{@{}lllccr@{}}
    \toprule
    Encoder & Checkpoint & Input & Max len & Pool & Dim \\
    \midrule
    ChemBERTa-77M        & \texttt{DeepChem/ChemBERTa-77M-MLM}        & SMILES  & 512 & mean & 384 \\
    PeptideCLM-2         & \texttt{aaronfeller/peptideclm-2-hybrid-small} & SMILES & 512 & mean & 512 \\
    MoLFormer-XL         & \texttt{ibm-research/MoLFormer-XL-both-10pct} & SMILES & 202 & mean & 768 \\
    SELFormer            & \texttt{HUBioDataLab/SELFormer}            & SELFIES & 512 & mean & 768 \\
    PepLand              & \texttt{pepland\_pharmhgt\_state.pt} (local) & graph & --- & avg & 300 \\
    ESM-2 (150M)         & \texttt{facebook/esm2\_t30\_150M\_UR50D}   & AA seq  & 1024 & mean & 640 \\
    PepBERT              & \texttt{dzjxzyd/PepBERT-large-UniRef90}    & AA seq  & 52 & mean & 320 \\
    \bottomrule
  \end{tabular}
\end{table}
%
\begin{table}[htbp]
  \centering
  \scriptsize
  \caption{Exact local checkpoint revisions. PepLand is identified by the
  SHA-256 checksum of its state file; other rows are repository revisions.}
  \label{tab_supp_revisions}
  \begin{tabular}{@{}ll@{}}
    \toprule
    Encoder & Revision or checksum \\
    \midrule
    ChemBERTa & \texttt{ed8a5374f2024ec8da53760af91a33fb8f6a15ff} \\
    PeptideCLM-2 & \texttt{5fcdfe177baaa524b0364179bfac274559dff1aa} \\
    MoLFormer & \texttt{7b12d946c181a37f6012b9dc3b002275de070314} \\
    SELFormer & \texttt{177d98b158e999a6cb7fc9743dbfe1e8a17c57e5} \\
    ESM-2 & \texttt{a695f6045e2e32885fa60af20c13cb35398ce30c} \\
    PepBERT & \texttt{17fa5929f75ec57380a679db5b3cf2696d3179af} \\
    PepLand & \texttt{20a9fbcbe7fd500c64858bcce42ecfa9350d6a4d1a79cdc10c1c42baf8879588} \\
    \bottomrule
  \end{tabular}
\end{table}

\FloatBarrier
\appendixparagraph{Input length and truncation.}{par:supp_truncation}
Context limits differ by an order of magnitude across the roster, and the
tokenizers differ in efficiency on the same molecules.
Table~\ref{tab_supp_token_lengths} tokenizes every released record with each
encoder's own tokenizer. The median protected peptide costs \num{143} tokens
under the atom-level SMILES vocabularies of ChemBERTa and MoLFormer-XL but
\num{52} under PeptideCLM-2's peptide-aware vocabulary. MoLFormer-XL's
\num{202}-token window therefore truncates \num{22.5}\% of the corpus, against
\num{6.1}\% for ChemBERTa, \num{5.0}\% for SELFormer, \num{3.9}\% for PepBERT,
and none for PeptideCLM-2 or ESM-2. Tokens beyond the limit are discarded
before pooling.

Table~\ref{tab_supp_truncation_rescore} rescores the saved out-of-fold
predictions of the companion runs on the records whose SMILES fits within
\num{202} tokens. No model is retrained: every prediction is held fixed and
only the set of scored records changes. On the Narita peptide-GroupKFold
binary task MoLFormer-XL rises from \num{0.753} to \num{0.801} on the
\num{972} records that fit, the only gain larger than \num{0.002}, and
reaches the level of ECFP+Desc-XGB on the same records (\num{0.796}, down
from \num{0.812}). On the augmented corpus the same
restriction leaves MoLFormer-XL unchanged (\num{0.730} to \num{0.731}) while
six of the other eight pipelines lose more than \num{0.02}. The pattern is
consistent with truncation contributing to MoLFormer-XL's deficit on the
historical corpus, but the subset also differs from the full corpus in peptide
length, composition, and class balance. These comparisons therefore do not
isolate truncation causally; that would require longer-context inference on
the same records.

\begin{center}
  \begin{minipage}{\textwidth}
  \centering
  \small
  \setlength{\tabcolsep}{5pt}
  \captionof{table}{Tokenized input length of the \num{1388} released records under each encoder's own tokenizer, special
  tokens included. ``Truncated'' counts records whose input exceeds
  the context limit used by the adapter.}
  \label{tab_supp_token_lengths}
  \begin{tabular}{@{}llrrrrrr@{}}
    \toprule
    Encoder & Tokenized input & Limit & Median & 95th pct. & Max & Truncated & Rate \\
    \midrule
    ChemBERTa-77M & SMILES & 512 & 143 & 625 & 938 & 84 & \num{6.1}\% \\
    PeptideCLM-2 & SMILES & 512 & 52 & 223 & 334 & 0 & \num{0.0}\% \\
    MoLFormer-XL & SMILES & 202 & 143 & 625 & 938 & 312 & \num{22.5}\% \\
    SELFormer & SELFIES & 512 & 111 & 507 & 764 & 69 & \num{5.0}\% \\
    PepLand & molecular graph & --- & --- & --- & --- & --- & --- \\
    ESM-2 & AA sequence & 1024 & 10 & 50 & 74 & 0 & \num{0.0}\% \\
    PepBERT & AA sequence & 52 & 8 & 48 & 72 & 54 & \num{3.9}\% \\
    \bottomrule
  \end{tabular}
  \end{minipage}
\end{center}

\begin{center}
  \begin{minipage}{\textwidth}
  \centering
  \small
  \setlength{\tabcolsep}{5pt}
  \captionof{table}{Peptide-GroupKFold binary macro-F1 of the saved
  companion predictions on all records and on the records whose SMILES
  fits MoLFormer-XL's \num{202}-token window. No model is retrained.
  $\Delta$ is subset minus all. PeptideCLM-2 is the MLM-base
  checkpoint.}
  \label{tab_supp_truncation_rescore}
  \begin{tabular}{@{}lcccccccc@{}}
    \toprule
    & \multicolumn{3}{c}{Narita} & & \multicolumn{3}{c}{Augmented} \\
    \cmidrule(lr){2-4}\cmidrule(lr){6-8}
    Model & All (\num{1284}) & Fits (\num{972}) & $\Delta$ & & All (\num{1388}) & Fits (\num{1076}) & $\Delta$ \\
    \midrule
    ChemBERTa-77M & $.767$ & $.760$ & $-.007$ & & $.788$ & $.784$ & $-.004$ \\
    PeptideCLM-2 MLM-base & $.817$ & $.819$ & $+.002$ & & $.816$ & $.785$ & $-.031$ \\
    MoLFormer-XL & $.753$ & $.801$ & $+.048$ & & $.730$ & $.731$ & $+.001$ \\
    SELFormer & $.681$ & $.671$ & $-.010$ & & $.714$ & $.667$ & $-.047$ \\
    PepLand & $.793$ & $.786$ & $-.006$ & & $.815$ & $.811$ & $-.004$ \\
    ESM-2 & $.797$ & $.797$ & $+.001$ & & $.739$ & $.704$ & $-.035$ \\
    PepBERT & $.716$ & $.703$ & $-.013$ & & $.745$ & $.711$ & $-.034$ \\
    \addlinespace
    ECFP-XGB & $.700$ & $.649$ & $-.051$ & & $.718$ & $.671$ & $-.047$ \\
    ECFP+Desc-XGB & $.812$ & $.796$ & $-.016$ & & $.785$ & $.761$ & $-.025$ \\
    \bottomrule
  \end{tabular}
  \end{minipage}
\end{center}

\FloatBarrier
\appendixsection{Predictive-Model Specifics}{sec:supp_model}

\appendixparagraph{Design row.}{par:supp_design_row}
Each peptide--solvent observation becomes one feature row: a peptide block
concatenated with a shared \num{268}-dimensional solvent block. Encoder rows use
the frozen embedding of Table~\ref{tab_supp_adapters} as the peptide block; the
classical baselines replace it with a \num{2048}-bit ECFP4 fingerprint
(\texttt{morgan\_gbt}) optionally augmented by \num{101} explicit peptide
descriptors (\texttt{informed\_gbt}). Table~\ref{tab_supp_solvent_block}
decomposes the solvent block~\citep{rogers2010ecfp}.

\begin{table}[htbp]
  \centering
  \small
  \setlength{\tabcolsep}{4pt}
  \caption{Solvent feature block appended to every design row (\num{268} dims).
  Mixtures are represented by a fraction-weighted linear average of each
  component's block.}
  \label{tab_supp_solvent_block}
  \begin{tabular}{lrl}
    \toprule
    Sub-block & Dims & Contents \\
    \midrule
    Hansen HSP         & \num{3}   & $\delta_D$, $\delta_P$, $\delta_H$ \\
    Lipinski           & \num{2}   & H-bond donors, acceptors \\
    Extended RDKit     & \num{7}   & LogP, TPSA, MW, etc. \\
    Morgan fingerprint & \num{256} & radius $2$, folded to \num{256} bits \\
    \midrule
    Total              & \num{268} & \\
    \bottomrule
  \end{tabular}
\end{table}

\appendixparagraph{Splits.}{par:supp_splits}
Both generalization splits are five-fold with seed \num{42}. The scaffold split
groups records by the Bemis--Murcko scaffold of the fully protected
peptide~\citep{bemis_murcko_1996};
peptide-GroupKFold groups by parent sequence so a peptide never appears in both
train and test. Within a split, fold $i$ is the test fold, fold
$(i+1)\bmod 5$ is validation, and the remaining folds train; this rotation
yields out-of-fold (OOF) predictions for every record while keeping
model selection off the test fold.

Table~\ref{tab_supp_split_diagnostics} makes the grouping-induced imbalance
explicit. The scaffold partition contains one dominant group (up to
\num{492} records), so its test folds are intentionally less balanced than the
parent-sequence partition. No grouping key crosses folds in either case.

\begin{table}[htbp]
  \centering
  \scriptsize
  \setlength{\tabcolsep}{3.5pt}
  \caption{Five-fold split diagnostics. ``Groups'' is the number of unique
  grouping keys; ``Max'' is the largest group. The final three columns give
  the minimum--maximum test-fold share (\%) for insoluble (I), partially
  soluble (P), and soluble (S) records.}
  \label{tab_supp_split_diagnostics}
  \begin{tabular}{@{}llrrrrrr@{}}
    \toprule
    Corpus & Split & Groups & Max & Test $n$ & I (\%) & P (\%) & S (\%) \\
    \midrule
    Narita & Scaffold & 38 & 437 & 207--437 & 13.9--41.2 & 4.2--8.1 & 51.7--78.0 \\
    Narita & Parent seq. & 67 & 48 & 253--261 & 19.7--38.3 & 4.2--9.4 & 55.7--75.2 \\
    Augmented & Scaffold & 53 & 492 & 224--492 & 12.9--39.8 & 4.9--8.5 & 53.9--78.6 \\
    Augmented & Parent seq. & 84 & 50 & 277--278 & 19.5--37.8 & 2.5--8.6 & 53.6--74.7 \\
    \bottomrule
  \end{tabular}
\end{table}
\FloatBarrier

\appendixparagraph{Ensemble and per-fold model selection.}{par:supp_ensemble}
The supervised head is an XGBoost classifier~\citep{chen2016xgboost}
(\texttt{objective="multi:softprob"}) trained as a seven-seed ensemble
(\texttt{seed\_base}~=~\num{42}). Each seed fits on a per-class (stratified)
bootstrap resample of the fold's train side, which preserves the class
distribution so no minority class is dropped. Inside each fold, a randomized
hyperparameter search on the rotational validation block selects the settings
the ensemble then trains with; the winner is logged per fold.
Table~\ref{tab_supp_hpgrid} gives the search space.

\begin{table}[htbp]
  \centering
  \small
  \setlength{\tabcolsep}{6pt}
  \caption{Per-fold randomized HP search space (selection metric: validation
  macro-F1).}
  \label{tab_supp_hpgrid}
  \begin{tabular}{@{}ll@{}}
    \toprule
    Hyperparameter & Candidate values \\
    \midrule
    \texttt{max\_depth}       & $\{3, 4, 6, 8\}$ \\
    \texttt{learning\_rate}   & $\{0.05, 0.1, 0.2\}$ \\
    \texttt{n\_estimators}    & $\{100, 200, 400\}$ \\
    \texttt{class\_weighting} & $\{$none, balanced, inverse$\}$ \\
    Trials drawn              & 8 (without replacement) \\
    \bottomrule
  \end{tabular}
\end{table}
\FloatBarrier

\appendixparagraph{Scoring.}{par:supp_scoring}
Paper metrics are computed directly from raw OOF probabilities. No calibrator
is fit or applied in paper mode. The implementation retains optional
multinomial calibration only for a genuinely external holdout, which is not
part of the public benchmark results.
Temperature is intentionally excluded as a feature: the Narita protocol
retested compounds hot only after they failed to dissolve cold, making
temperature a consequence of the outcome rather than an independent predictor.

\appendixparagraph{Uncertainty.}{par:supp_uncertainty}
Every reported metric is computed from pooled OOF predictions with a percentile
bootstrap \num{95}\% confidence interval~\citep{efron1993bootstrap}:
\num{1000} cluster-level resamples
with replacement, seed \num{0}. The cluster is the protected-peptide scaffold
for scaffold splits and the parent sequence for peptide-GroupKFold. Pairwise
comparisons reuse the same sampled clusters for both models and take the
macro-F1 difference directly; a difference is called significant only when its
interval excludes zero.

\appendixparagraph{Reproducibility and compute.}{par:supp_artifacts}
CV, ensemble, HP-search, and bootstrap seeds are \num{42}, \num{42}, \num{0},
and \num{0}, respectively. The reported results use the archived
out-of-fold predictions of the original evaluation except for the eight
MoLFormer cells, which were rerun after non-finite cached embeddings were
detected. The solvent-prior control is computed from training rows only.
Embedding and model work ran on single-GPU nodes (NVIDIA A10G, \num{24}\,GB)
and corpus and descriptor computation on \num{16}-vCPU CPU nodes, in a locked
Python environment; wall-clock times were not retained.

\appendixsection{Extended Results}{sec:supp_extended_results}

The main paper reports the exact pooled OOF macro-F1 values and
cluster-bootstrap confidence intervals across all eight corpus--split--task
cells (Table~4). This section complements that numeric leaderboard with an
across-cell visualization, reference floors, baseline accuracy, and paired
comparisons.

\begin{figure}[htbp]
  \centering
  \includegraphics[width=\linewidth]{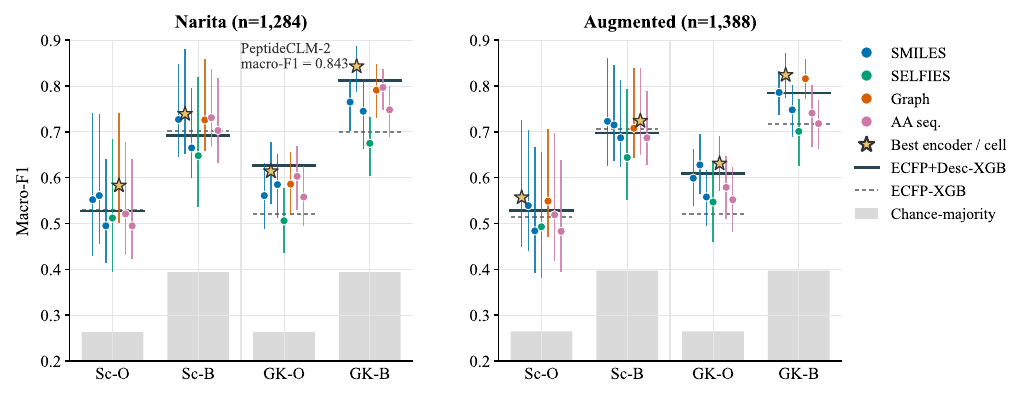}
  \caption{Visual comparison of the final paper results. Points and \num{95}\%
  cluster-bootstrap confidence intervals show raw-OOF macro-F1 for the seven
  frozen encoders across Narita and augmented corpora. Colors denote encoder
  representation families, and stars mark the best encoder in each cell.
  Solid and dashed horizontal lines show ECFP+Desc-XGB and ECFP-XGB,
  respectively; gray bars show the chance-majority floor.
  \textbf{Sc} = scaffold split, \textbf{GK} = peptide-GroupKFold,
  \textbf{O} = ordinal, and \textbf{B} = binary.}
  \label{fig:supp_performance_overview}
\end{figure}

\appendixparagraph{Performance overview.}{par:supp_overview}
Figure~\ref{fig:supp_performance_overview} visualizes the same final results
reported in main Table~4. Binary prediction is consistently easier than the
three-class ordinal task. PeptideCLM-2 attains the highest encoder score,
\num{0.843}, on Narita peptide-GroupKFold binary prediction, but the leading
encoder varies across cells and the intervals commonly overlap the
chemistry-aware baselines. Confidence intervals resample scaffold groups for
scaffold evaluation and parent-sequence groups for peptide-GroupKFold, thereby
preserving dependence among records from the same evaluation group.

\appendixparagraph{Reference floors.}{par:supp_floors}
Table~\ref{tab_supp_floor} gives the majority-class floor
(\texttt{chance\_majority}), which predicts the training-fold majority class
for every record and which every encoder must clear. The ternary macro-F1
floor is \num{0.263}--\num{0.265}, \emph{below} the naive uniform-random
reference value of \num{0.33}, because macro-F1 assigns zero recall to the
two classes that are never predicted. It is a reference baseline, not a
universal mathematical lower bound on macro-F1.

\begin{center}
  \begin{minipage}{\textwidth}
  \centering
  \small
  \setlength{\tabcolsep}{5pt}
  \captionof{table}{Majority-class macro-F1 floor. O = ordinal, B = binary.}
  \label{tab_supp_floor}
  \begin{tabular}{@{}llc@{}}
    \toprule
    Corpus & Task & Macro-F1 \\
    \midrule
    Narita     & O & 0.263 \\
    Narita     & B & 0.394 \\
    Augmented  & O & 0.265 \\
    Augmented  & B & 0.397 \\
    \bottomrule
  \end{tabular}
  \end{minipage}
\end{center}

\appendixparagraph{Baseline accuracy companion.}{par:supp_baseline_accuracy}
Table~\ref{tab_supp_baseline_acc} reports OOF accuracy for the two chemistry
baselines, complementing the macro-F1 view in the main leaderboard. Accuracy is
dominated by the majority (soluble) class, so it moves less than macro-F1 across
splits; the informed descriptors help most under peptide-GroupKFold.

\begin{center}
  \begin{minipage}{\textwidth}
  \centering
  \small
  \setlength{\tabcolsep}{4pt}
  \captionof{table}{OOF accuracy for the classical baselines (point estimates;
  see main Table~4 for macro-F1 with CIs). Sc = scaffold, GK = peptide-GroupKFold.}
  \label{tab_supp_baseline_acc}
  \begin{tabular}{@{}llcc@{}}
    \toprule
    Corpus & Split/Task & \texttt{morgan\_gbt} & \texttt{informed\_gbt} \\
    \midrule
    Narita    & Sc / O & 0.733 & 0.733 \\
    Narita    & GK / O & 0.688 & 0.800 \\
    Narita    & Sc / B & 0.753 & 0.746 \\
    Narita    & GK / B & 0.717 & 0.829 \\
    Augmented  & Sc / O & 0.736 & 0.734 \\
    Augmented  & GK / O & 0.697 & 0.775 \\
    Augmented  & Sc / B & 0.755 & 0.748 \\
    Augmented  & GK / B & 0.738 & 0.806 \\
    \bottomrule
  \end{tabular}
  \end{minipage}
\end{center}

\appendixparagraph{Paired comparisons.}{par:supp_paired}
Table~\ref{tab_supp_paired_delta} reports all \num{56} foundation-model
comparisons against ECFP+Desc-XGB. Each difference is computed within the same
paired cluster-bootstrap resamples as
$\Delta=\text{FM macro-F1}-\text{ECFP+Desc-XGB macro-F1}$.
Table~\ref{tab_supp_paired_delta_significant} restores the paired
cluster-bootstrap \num{95}\% intervals for the \num{9} comparisons whose
intervals exclude zero. All nine are negative; none significantly favors a
foundation model. They are also concentrated: every one belongs to SELFormer
or PepBERT, so the remaining five encoders, ChemBERTa-77M, PeptideCLM-2,
MoLFormer-XL, PepLand and ESM-2, have unresolved differences from
ECFP+Desc-XGB in all eight cells. Intervals that include zero do not establish
equivalence or exclude practically meaningful differences.
Significance is comparison-wise, without a
multiple-comparison correction.

\providecommand{\sigyes}{\textcolor{green!50!black}{\ensuremath{\checkmark}}}
\providecommand{\signo}{\textcolor{red!75!black}{\ensuremath{\times}}}
\providecommand{\pairdelta}[2]{$#1\;#2$}

\begin{center}
  \begin{minipage}{\textwidth}
  \centering
  \scriptsize
  \setlength{\tabcolsep}{4pt}
  \renewcommand{\arraystretch}{1.05}
  \captionof{table}{All signed raw-OOF macro-F1 differences versus
  ECFP+Desc-XGB. A green \sigyes\ indicates that the paired cluster-bootstrap
  \num{95}\% interval excludes zero; a red \signo\ indicates that it includes
  zero.
  \textbf{Sc} = scaffold split, \textbf{GK} = peptide-GroupKFold,
  \textbf{O} = ordinal, and \textbf{B} = binary.}
  \label{tab_supp_paired_delta}
  \begin{tabular}{@{}lcccc@{}}
    \toprule
    Encoder & Sc-O & Sc-B & GK-O & GK-B \\
    \midrule
    \multicolumn{5}{@{}l}{\textit{Narita}} \\
    ChemBERTa-77M & \pairdelta{+.025}{\signo} & \pairdelta{+.035}{\signo} & \pairdelta{-.066}{\signo} & \pairdelta{-.046}{\signo} \\
    PeptideCLM-2 & \pairdelta{+.033}{\signo} & \pairdelta{+.047}{\signo} & \pairdelta{-.013}{\signo} & \pairdelta{+.032}{\signo} \\
    MoLFormer-XL & \pairdelta{-.033}{\signo} & \pairdelta{-.027}{\signo} & \pairdelta{-.042}{\signo} & \pairdelta{-.067}{\signo} \\

    SELFormer & \pairdelta{-.016}{\signo} & \pairdelta{-.044}{\signo} & \pairdelta{-.121}{\sigyes} & \pairdelta{-.137}{\sigyes} \\
    PepLand & \pairdelta{+.056}{\signo} & \pairdelta{+.033}{\signo} & \pairdelta{-.041}{\signo} & \pairdelta{-.021}{\signo} \\
    ESM-2 & \pairdelta{-.006}{\signo} & \pairdelta{+.039}{\signo} & \pairdelta{-.024}{\signo} & \pairdelta{-.014}{\signo} \\
    PepBERT & \pairdelta{-.033}{\signo} & \pairdelta{+.011}{\signo} & \pairdelta{-.070}{\sigyes} & \pairdelta{-.063}{\sigyes} \\
    \addlinespace
    \multicolumn{5}{@{}l}{\textit{Augmented}} \\
    ChemBERTa-77M & \pairdelta{+.029}{\signo} & \pairdelta{+.027}{\signo} & \pairdelta{-.010}{\signo} & \pairdelta{.000}{\signo} \\
    PeptideCLM-2 & \pairdelta{+.011}{\signo} & \pairdelta{+.018}{\signo} & \pairdelta{+.019}{\signo} & \pairdelta{+.039}{\signo} \\
    MoLFormer-XL & \pairdelta{-.044}{\signo} & \pairdelta{-.010}{\signo} & \pairdelta{-.052}{\signo} & \pairdelta{-.038}{\signo} \\

    SELFormer & \pairdelta{-.034}{\signo} & \pairdelta{-.052}{\sigyes} & \pairdelta{-.062}{\sigyes} & \pairdelta{-.084}{\sigyes} \\
    PepLand & \pairdelta{+.021}{\signo} & \pairdelta{+.012}{\signo} & \pairdelta{+.021}{\signo} & \pairdelta{+.031}{\signo} \\
    ESM-2 & \pairdelta{-.009}{\signo} & \pairdelta{+.028}{\signo} & \pairdelta{-.031}{\signo} & \pairdelta{-.045}{\signo} \\
    PepBERT & \pairdelta{-.045}{\sigyes} & \pairdelta{-.009}{\signo} & \pairdelta{-.057}{\signo} & \pairdelta{-.068}{\sigyes} \\
    \bottomrule
  \end{tabular}
  \end{minipage}
\end{center}

\begin{center}
  \begin{minipage}{\textwidth}
  \centering
  \scriptsize
  \setlength{\tabcolsep}{3pt}
  \captionof{table}{Significant raw-OOF macro-F1 differences versus
  ECFP+Desc-XGB with paired cluster-bootstrap \num{95}\% intervals.}
  \label{tab_supp_paired_delta_significant}
  \begin{tabular}{@{}llll@{}}
    \toprule
    Corpus & Cell & Encoder & $\Delta$ macro-F1 [\num{95}\% CI] \\
    \midrule
    Narita & GK / O & SELFormer & $-.121\ [-.176,-.061]$ \\
    Narita & GK / O & PepBERT & $-.070\ [-.123,-.019]$ \\
    Narita & GK / B & SELFormer & $-.137\ [-.193,-.073]$ \\
    Narita & GK / B & PepBERT & $-.063\ [-.104,-.024]$ \\
    Augmented & Sc / O & PepBERT & $-.045\ [-.103,-.007]$ \\
    Augmented & Sc / B & SELFormer & $-.052\ [-.127,-.003]$ \\
    Augmented & GK / O & SELFormer & $-.062\ [-.116,-.008]$ \\
    Augmented & GK / B & SELFormer & $-.084\ [-.130,-.039]$ \\
    Augmented & GK / B & PepBERT & $-.068\ [-.128,-.013]$ \\
    \bottomrule
  \end{tabular}
  \end{minipage}
\end{center}

\begin{figure}[!htb]
  \centering
  \includegraphics[width=\linewidth]{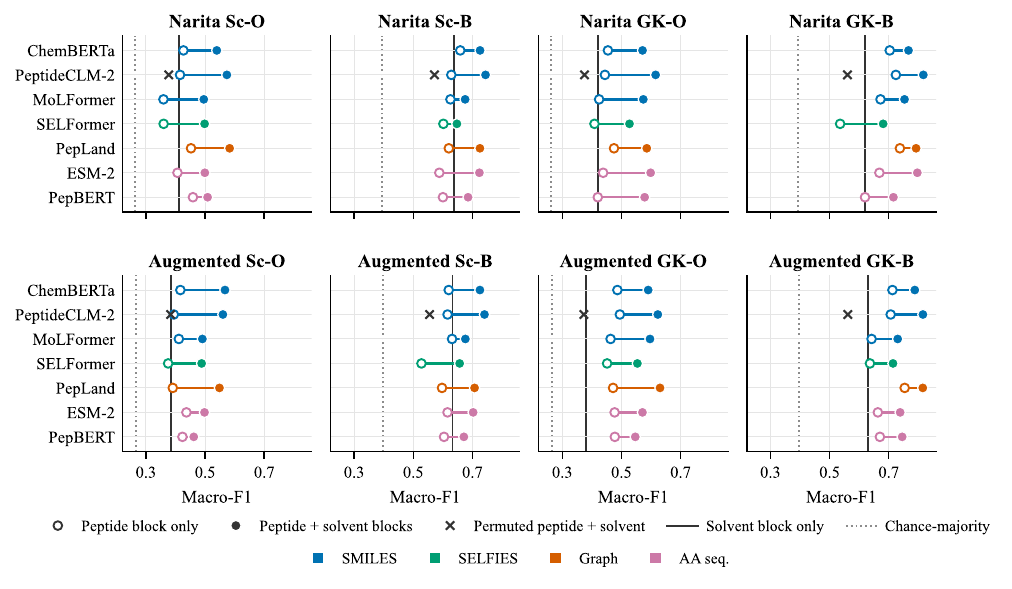}
  \caption{Feature-block ablations across the eight settings of
  Table~\ref{tab_supp_ablation_grid}. For each encoder, the open marker is the
  peptide block alone and the filled marker the peptide block with the solvent
  block. The cross is the permuted PeptideCLM-2 block with the solvent block,
  the solid line the solvent block alone, and the dotted line the
  chance-majority floor. Colors denote representation families. All values are
  pooled OOF macro-F1 point estimates from the companion runs; PeptideCLM-2 is
  the MLM-base checkpoint.
  \textbf{Sc} = scaffold split, \textbf{GK} = peptide-GroupKFold,
  \textbf{O} = ordinal, and \textbf{B} = binary.}
  \label{fig:supp_ablation_grid}
\end{figure}

\appendixparagraph{Feature-block ablations.}{par:supp_feature_ablations}
Each design row concatenates a peptide block and a solvent block, so a score
alone does not say which block carries the signal.
Table~\ref{tab_supp_ablation_grid} separates them for all seven encoders
across the eight corpus/split/task settings, with matched folds, head, search
protocol, and seven seeds; Figure~\ref{fig:supp_ablation_grid} shows the same
grid. Four readings follow. First, solvent information alone is a substantial
predictor. On Narita peptide-GroupKFold binary prediction the learned solvent
block reaches \num{0.620} against a majority-class floor of \num{0.394}, and
a training-fold solvent prior that involves no learning reaches \num{0.607}.
Second, the peptide block contributes in every setting: all \num{56} combined
encoder pipelines exceed both their peptide-only counterpart and the
solvent-only control in point macro-F1, by a median of \num{0.113} over
solvent-only (range \num{0.010} to \num{0.250}). Third, neither block
suffices alone: peptide-only inputs exceed the solvent-only control in
\num{35} of \num{56} cases, \num{22} of \num{28} for the ordinal task and
\num{13} of \num{28} for the binary task. Fourth, permuting the PeptideCLM-2
MLM-base block across records, which preserves its dimensionality but destroys
the peptide--label association, scores below the solvent-only control in all
eight settings, so the gain is not explained by input width alone.

These are point estimates. They do not establish \num{56} statistically
significant differences, and a single permutation cannot rule out every
capacity or optimization explanation. The companion runs are also distinct
from the archived headline evaluation, particularly MLM-base versus
hybrid-small for PeptideCLM-2 and the separately regenerated MoLFormer
predictions of main Table~4.

\begin{center}
  \begin{minipage}{\textwidth}
  \centering
  \scriptsize
  \setlength{\tabcolsep}{5pt}
  \renewcommand{\arraystretch}{1.05}
  \captionof{table}{Feature-block ablations across all eight settings:
  pooled OOF macro-F1 point estimates under identical folds, head,
  hyperparameter search, and seven seeds. Encoder rows are companion
  runs; PeptideCLM-2 is the MLM-base checkpoint, not the hybrid-small
  checkpoint of main Table~4. The chance-majority and solvent-prior rows
  repeat main Table~4.
  \textbf{Sc} = scaffold split, \textbf{GK} = peptide-GroupKFold,
  \textbf{O} = ordinal, and \textbf{B} = binary.}
  \label{tab_supp_ablation_grid}
  \begin{tabular}{@{}lcccccccc@{}}
    \toprule
    & \multicolumn{4}{c}{Narita} & \multicolumn{4}{c}{Augmented} \\
    \cmidrule(lr){2-5}\cmidrule(lr){6-9}
    Input & Sc-O & Sc-B & GK-O & GK-B & Sc-O & Sc-B & GK-O & GK-B \\
    \midrule
    \multicolumn{9}{@{}l}{\textit{No peptide representation}} \\
    Chance-majority & $.263$ & $.394$ & $.263$ & $.394$ & $.265$ & $.397$ & $.265$ & $.397$ \\
    Solvent prior (training fold) & $.372$ & $.591$ & $.382$ & $.607$ & $.370$ & $.578$ & $.362$ & $.573$ \\
    Solvent block only & $.411$ & $.637$ & $.421$ & $.620$ & $.386$ & $.633$ & $.380$ & $.631$ \\
    Solvent block + residue count & $.428$ & $.595$ & $.469$ & $.641$ & $.409$ & $.583$ & $.453$ & $.614$ \\
    \addlinespace
    \multicolumn{9}{@{}l}{\textit{Peptide block only (no solvent features)}} \\
    ChemBERTa-77M & $.427$ & $.659$ & $.454$ & $.703$ & $.416$ & $.620$ & $.486$ & $.713$ \\
    PeptideCLM-2 MLM-base & $.415$ & $.629$ & $.444$ & $.724$ & $.394$ & $.616$ & $.495$ & $.707$ \\
    MoLFormer-XL & $.359$ & $.626$ & $.425$ & $.672$ & $.411$ & $.631$ & $.463$ & $.642$ \\
    SELFormer & $.360$ & $.602$ & $.409$ & $.536$ & $.375$ & $.528$ & $.452$ & $.636$ \\
    PepLand & $.452$ & $.620$ & $.475$ & $.738$ & $.391$ & $.597$ & $.472$ & $.754$ \\
    ESM-2 & $.407$ & $.588$ & $.438$ & $.668$ & $.437$ & $.616$ & $.477$ & $.663$ \\
    PepBERT & $.459$ & $.600$ & $.420$ & $.620$ & $.423$ & $.604$ & $.478$ & $.670$ \\
    \addlinespace
    \multicolumn{9}{@{}l}{\textit{Peptide block + solvent block}} \\
    ChemBERTa-77M & $.540$ & $.726$ & $.571$ & $.767$ & $.567$ & $.725$ & $.590$ & $.788$ \\
    PeptideCLM-2 MLM-base & $.574$ & $.744$ & $.616$ & $.817$ & $.560$ & $.741$ & $.623$ & $.816$ \\
    MoLFormer-XL & $.496$ & $.675$ & $.574$ & $.753$ & $.491$ & $.676$ & $.597$ & $.730$ \\
    SELFormer & $.498$ & $.648$ & $.527$ & $.681$ & $.488$ & $.657$ & $.554$ & $.714$ \\
    PepLand & $.583$ & $.726$ & $.586$ & $.793$ & $.549$ & $.707$ & $.631$ & $.815$ \\
    ESM-2 & $.499$ & $.724$ & $.599$ & $.797$ & $.498$ & $.703$ & $.571$ & $.739$ \\
    PepBERT & $.509$ & $.685$ & $.579$ & $.716$ & $.462$ & $.671$ & $.547$ & $.745$ \\
    \addlinespace
    \multicolumn{9}{@{}l}{\textit{Permuted peptide block + solvent block}} \\
    Shuffled PeptideCLM-2 MLM-base & $.377$ & $.572$ & $.375$ & $.560$ & $.384$ & $.555$ & $.373$ & $.562$ \\
    \bottomrule
  \end{tabular}
  \end{minipage}
\end{center}

\appendixparagraph{Explicit descriptors alongside the encoder.}{par:supp_encoder_descriptors}
A frozen encoder could be failing to match ECFP+Desc-XGB because it never sees
the global physicochemical properties that the informed baseline is given
explicitly. Table~\ref{tab_supp_encoder_descriptors} tests that directly by
appending the same \num{101}-dimensional explicit peptide descriptor block
used by ECFP+Desc-XGB to each frozen encoder embedding, leaving the folds,
head, hyperparameter search and bootstrap unchanged. The median and mean
changes across \num{56} combinations are both \num{-0.001}; \num{25} changes
are positive. These point estimates are descriptive. Marginal confidence
intervals for the underlying scores cannot establish uncertainty in their
paired differences, and the results do not demonstrate that explicit
features are redundant with encoder embeddings.

\begin{center}
  \begin{minipage}{\textwidth}
  \centering
  \scriptsize
  \setlength{\tabcolsep}{4pt}
  \renewcommand{\arraystretch}{1.05}
  \captionof{table}{Change in pooled raw-OOF macro-F1 from appending the
  \num{101}-d explicit peptide descriptor block to each frozen encoder, under
  identical folds, head, hyperparameter search and bootstrap. Positive values
  favour the encoder-plus-descriptor model. No equivalence or significance
  conclusion is drawn from these point differences.
  \textbf{Sc} = scaffold split, \textbf{GK} = peptide-GroupKFold,
  \textbf{O} = ordinal, and \textbf{B} = binary.}
  \label{tab_supp_encoder_descriptors}
  \begin{tabular}{@{}lcccccccc@{}}
    \toprule
    & \multicolumn{4}{c}{Narita} & \multicolumn{4}{c}{Augmented} \\
    \cmidrule(lr){2-5}\cmidrule(lr){6-9}
    Encoder & Sc-O & Sc-B & GK-O & GK-B & Sc-O & Sc-B & GK-O & GK-B \\
    \midrule
    ChemBERTa-77M & $+.005$ & $-.032$ & $-.010$ & $-.001$ & $-.000$ & $-.020$ & $-.001$ & $+.007$ \\
    PeptideCLM-2 & $-.046$ & $-.018$ & $+.001$ & $-.003$ & $-.003$ & $-.007$ & $-.017$ & $-.002$ \\
    MoLFormer-XL & $+.005$ & $-.019$ & $+.006$ & $+.011$ & $-.018$ & $-.007$ & $+.007$ & $-.000$ \\
    SELFormer & $-.008$ & $-.010$ & $-.020$ & $-.011$ & $+.011$ & $+.001$ & $+.014$ & $+.007$ \\
    PepLand & $-.009$ & $-.006$ & $+.015$ & $-.002$ & $+.023$ & $-.013$ & $-.015$ & $-.008$ \\
    ESM-2 & $+.003$ & $-.014$ & $+.011$ & $+.013$ & $-.013$ & $+.009$ & $+.027$ & $+.013$ \\
    PepBERT & $-.006$ & $-.011$ & $+.020$ & $+.047$ & $+.015$ & $+.003$ & $+.014$ & $+.017$ \\
    \bottomrule
  \end{tabular}
  \end{minipage}
\end{center}

\begin{figure}[htbp]
  \centering
  \includegraphics[width=\linewidth]{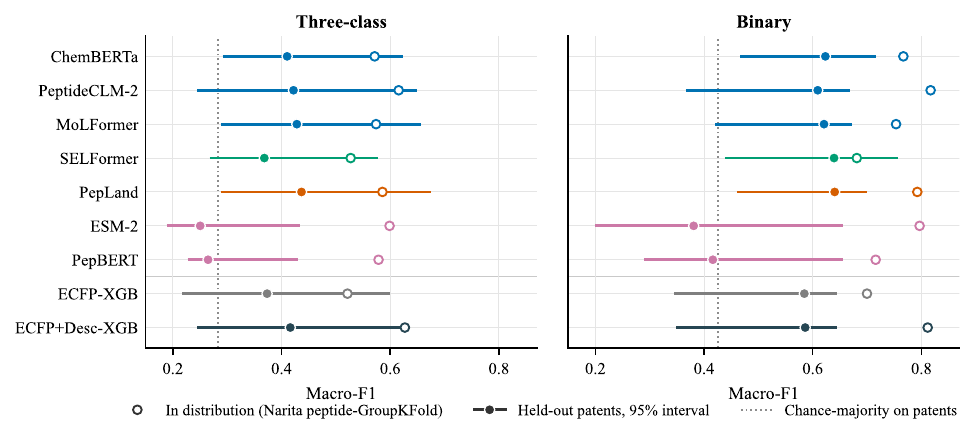}
  \caption{Cross-source transfer. Filled markers and bars show macro-F1 with
  \num{95}\% cluster-bootstrap intervals on the \num{104} held-out patent
  records after training on the Narita corpus. Open markers show the companion
  in-distribution Narita peptide-GroupKFold score of the same pipeline, and the
  dotted line the chance-majority score on the patent records. Encoder colors
  denote representation families as in Figure~\ref{fig:supp_ablation_grid};
  the last two rows are the fingerprint baselines. PeptideCLM-2 is the
  MLM-base checkpoint.}
  \label{fig:supp_cross_source}
\end{figure}

\appendixparagraph{Transfer to an unseen source.}{par:supp_cross_source}
Both splits in the main evaluation partition a pool that is
\num{92.5}\% one historical programme, so neither tests transfer across
sources. Table~\ref{tab_supp_cross_source} and
Figure~\ref{fig:supp_cross_source} report the held-out-corpus experiment: every model is trained on all \num{1284} Narita-era records and
scored on the \num{104} process-patent records, which are withheld as an
entire corpus rather than sampled into folds. Intervals resample the
\num{17} parent-sequence clusters the patent corpus contains.
Three readings follow. First, every point estimate falls, by a median of
\num{0.161} on the ordinal and \num{0.152} on the binary task, so in-distribution
scores on this benchmark overstate what the same pipeline achieves on a
source it has not seen. Second, the roster reorders, and in both directions.
The five encoders that read the protected structure all land above both
fingerprint baselines on the binary task, \num{0.609} to \num{0.640} against
\num{0.586} for ECFP+Desc-XGB and \num{0.585} for ECFP-XGB, even though four
of those five score below ECFP+Desc-XGB in distribution; paired against
ECFP+Desc-XGB on the patent corpus they run from $+\num{0.023}$ to
$+\num{0.054}$. The two encoders that read only the bare amino-acid sequence
move the other way and fall to the majority-class floor, ESM-2 at
\num{0.381} and PepBERT at \num{0.416} against \num{0.425}, with paired
deltas of $-\num{0.205}$ and $-\num{0.170}$ against ECFP+Desc-XGB. That
split is consistent with the two corpora differing in protecting-group
chemistry, which a sequence-only input cannot represent, though the present
data cannot establish that mechanism. Third, and limiting both readings, the
experiment is underpowered. With \num{17} clusters only ChemBERTa
($+\num{0.198}$ $[+\num{0.032}, +\num{0.312}]$) and PepLand
($+\num{0.215}$ $[+\num{0.048}, +\num{0.306}]$) separate from the
majority-class baseline on the binary task, no two models separate from one
another, and every paired encoder-versus-ECFP+Desc-XGB interval spans zero.
We therefore report the level drop as the finding and treat the reordering,
in both directions, as a hypothesis that a larger external set would have to
settle.

\begin{center}
  \begin{minipage}{\textwidth}
  \centering
  \scriptsize
  \setlength{\tabcolsep}{4pt}
  \renewcommand{\arraystretch}{1.05}
  \captionof{table}{Cross-source transfer. Models are trained on all
  \num{1284} Narita-era records and scored on the \num{104} process-patent
  records held out as an entire corpus. Macro-F1 with \num{95}\%
  cluster-bootstrap intervals over the \num{17} parent-sequence clusters
  present in the patent corpus ($\num{1000}$ resamples, seed \num{0}).
  In-distribution reference columns are companion Narita peptide-GroupKFold
  ablation runs, which can differ from Table~4. PeptideCLM-2 here uses
  MLM-base, whereas Table~4 uses hybrid-small. $\Delta$ is transfer minus in-distribution.}
  \label{tab_supp_cross_source}
  \begin{tabular}{@{}lccccccc@{}}
    \toprule
    & \multicolumn{3}{c}{Ordinal} & & \multicolumn{3}{c}{Binary} \\
    \cmidrule(lr){2-4}\cmidrule(lr){6-8}
    Model & In-dist. & Transfer & $\Delta$ & & In-dist. & Transfer & $\Delta$ \\
    \midrule
    ChemBERTa-77M & $.571$ & $.410\ [.291,.623]$ & $-.161$ & & $.767$ & $.623\ [.466,.716]$ & $-.144$ \\
PeptideCLM-2 & $.616$ & $.422\ [.245,.650]$ & $-.194$ & & $.817$ & $.609\ [.367,.669]$ & $-.208$ \\
MoLFormer-XL & $.574$ & $.428\ [.288,.657]$ & $-.146$ & & $.753$ & $.621\ [.421,.673]$ & $-.133$ \\
SELFormer & $.527$ & $.368\ [.268,.577]$ & $-.159$ & & $.681$ & $.639\ [.439,.757]$ & $-.042$ \\
PepLand & $.586$ & $.437\ [.288,.675]$ & $-.149$ & & $.793$ & $.640\ [.461,.699]$ & $-.152$ \\
ESM-2 & $.599$ & $.250\ [.189,.433]$ & $-.348$ & & $.797$ & $.381\ [.199,.657]$ & $-.416$ \\
PepBERT & $.579$ & $.265\ [.227,.430]$ & $-.314$ & & $.716$ & $.416\ [.289,.655]$ & $-.300$ \\
ECFP-XGB & $.521$ & $.373\ [.218,.600]$ & $-.148$ & & $.700$ & $.585\ [.345,.644]$ & $-.115$ \\
ECFP+Desc-XGB & $.627$ & $.416\ [.245,.636]$ & $-.211$ & & $.812$ & $.586\ [.349,.645]$ & $-.225$ \\

    Chance-majority & $.263$ & $.284\ [.228,.306]$ & $+.021$ & & $.394$ & $.425\ [.342,.459]$ & $+.031$ \\
    \bottomrule
  \end{tabular}
  \end{minipage}
\end{center}

\FloatBarrier

\begin{figure}[!htb]
  \centering
  \includegraphics[width=\linewidth]{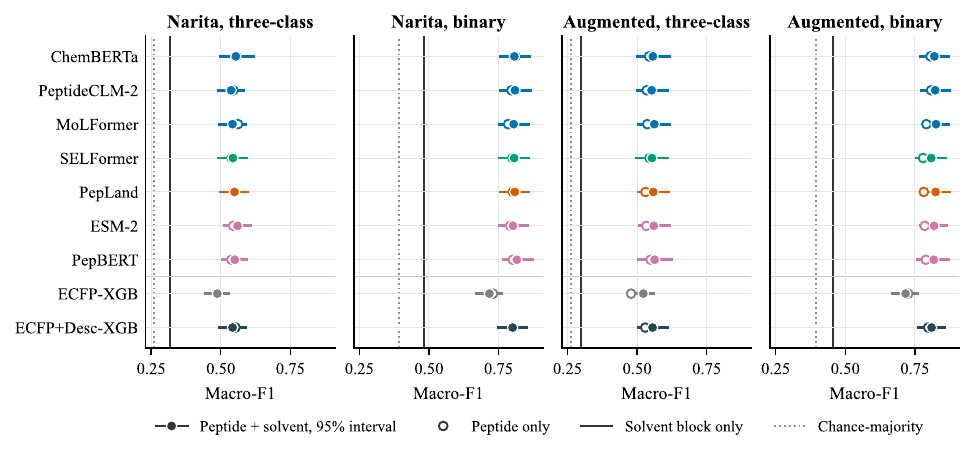}
  \caption{Solvent-held-out evaluation. Filled markers and bars show pooled
  OOF macro-F1 with \num{95}\% solvent-cluster bootstrap intervals for models
  given the peptide representation and the solvent block; open markers show
  the same models without the solvent block. The solid vertical line is the
  solvent block alone and the dotted line the chance-majority score. Encoder
  colors denote representation families as in
  Figure~\ref{fig:supp_ablation_grid}; the last two rows are the fingerprint
  baselines.}
  \label{fig:supp_solvent_holdout}
\end{figure}

\appendixparagraph{Held-out solvents.}{par:supp_solvent_holdout}
Under both main splits nearly every test solvent also occurs in training, so
neither measures transfer to a solvent the model has not seen.
Tables~\ref{tab_supp_solvent_holdout_ordinal}
and~\ref{tab_supp_solvent_holdout_binary} and
Figure~\ref{fig:supp_solvent_holdout} report a dedicated test. We keep the
pure-solvent records, \num{1236} Narita records in \num{24} solvents and
\num{1331} augmented records in \num{35}, because a mixture shares components
with pure solvents that would sit in other folds. Five-fold GroupKFold over
the solvent then keeps every test solvent out of training and validation. The
XGBoost head, per-fold hyperparameter search, seeds, and \num{268}-d solvent
block are those of the peptide-GroupKFold configuration. Each model is run
with and without the solvent block, and the solvent block is run alone.
Intervals resample whole solvents, the held-out unit.

Three readings follow. First, scores on held-out solvents are high: the seven
encoders reach \num{0.802} to \num{0.816} on the Narita binary task and
\num{0.809} to \num{0.826} on the augmented one. Second, the solvent
descriptors contribute little of that. Removing the solvent block changes
encoder scores by between $-\num{0.020}$ and $+\num{0.042}$, and only one of
the \num{36} paired differences has an interval that excludes zero, ECFP-XGB
on the augmented three-class task at $+\num{0.044}$
$[+\num{0.013}, +\num{0.071}]$. The solvent block alone scores \num{0.483}
and \num{0.457} on the two binary tasks against majority-class floors of
\num{0.392} and \num{0.394}. Under peptide-GroupKFold, where test solvents
recur in training, the same block scores \num{0.620} and \num{0.631}
(Table~\ref{tab_supp_ablation_grid}); those runs include mixture records, so
the comparison is indicative, not matched. Third, the explanation is
structural. Peptides are not held out in this split: every Narita test record
and \num{98.6}\% of augmented test records have their protected structure in
the training folds, observed in other solvents. A model can therefore predict from
how the same peptide behaved elsewhere, and a peptide-only model does exactly
that. The scores show that a peptide's solubility is correlated across
solvents; they do not show that the solvent descriptors extrapolate to a new
solvent. With \num{24} and \num{35} solvent clusters the intervals are wide,
so a small benefit from the solvent block is not excluded, only unresolved.
Levels are not comparable with Table~4, which holds out peptides and includes
mixtures.

\begin{center}
  \begin{minipage}{\textwidth}
  \centering
  \scriptsize
  \setlength{\tabcolsep}{4pt}
  \renewcommand{\arraystretch}{1.05}
  \captionof{table}{Solvent-held-out evaluation, three-class task:
  pooled OOF macro-F1 on pure-solvent records under five-fold
  GroupKFold over the solvent. Intervals are \num{95}\%
  bootstrap intervals that resample whole solvents. $\Delta$
  is peptide plus solvent minus peptide only, on matched
  resamples.}
  \label{tab_supp_solvent_holdout_ordinal}
  \begin{tabular}{@{}lccccccc@{}}
    \toprule
    & \multicolumn{3}{c}{Narita (\num{1236} records, \num{24} solvents)} & & \multicolumn{3}{c}{Augmented (\num{1331} records, \num{35} solvents)} \\
    \cmidrule(lr){2-4}\cmidrule(lr){6-8}
    Model & Peptide + solvent & Peptide only & $\Delta$ & & Peptide + solvent & Peptide only & $\Delta$ \\
    \midrule
    ChemBERTa-77M & $.554\ [.492,.625]$ & $.556$ & $-.002\ [-.045,+.047]$ & & $.557\ [.497,.621]$ & $.543$ & $+.014\ [-.043,+.074]$ \\
    PeptideCLM-2 & $.537\ [.485,.587]$ & $.545$ & $-.008\ [-.043,+.031]$ & & $.552\ [.495,.614]$ & $.534$ & $+.018\ [-.026,+.070]$ \\
    MoLFormer-XL & $.542\ [.490,.595]$ & $.562$ & $-.020\ [-.078,+.039]$ & & $.562\ [.501,.623]$ & $.537$ & $+.025\ [-.030,+.084]$ \\
    SELFormer & $.544\ [.488,.597]$ & $.539$ & $+.005\ [-.042,+.055]$ & & $.553\ [.494,.616]$ & $.545$ & $+.009\ [-.043,+.066]$ \\
    PepLand & $.549\ [.494,.602]$ & $.547$ & $+.002\ [-.037,+.045]$ & & $.558\ [.501,.616]$ & $.530$ & $+.028\ [-.017,+.081]$ \\
    ESM-2 & $.560\ [.508,.613]$ & $.545$ & $+.016\ [-.026,+.055]$ & & $.560\ [.502,.621]$ & $.533$ & $+.027\ [-.027,+.080]$ \\
    PepBERT & $.550\ [.500,.596]$ & $.538$ & $+.012\ [-.029,+.056]$ & & $.563\ [.499,.629]$ & $.549$ & $+.014\ [-.042,+.071]$ \\
    \addlinespace
    ECFP-XGB & $.488\ [.439,.533]$ & $.489$ & $-.001\ [-.044,+.046]$ & & $.522\ [.474,.565]$ & $.478$ & $+.044\ [+.013,+.071]$ \\
    ECFP+Desc-XGB & $.542\ [.490,.594]$ & $.553$ & $-.010\ [-.045,+.031]$ & & $.555\ [.498,.616]$ & $.529$ & $+.026\ [-.024,+.076]$ \\
    \addlinespace
    Solvent block only & $.319\ [.255,.364]$ & --- & --- & & $.299\ [.263,.335]$ & --- & --- \\
    Chance-majority & $.261\ [.245,.275]$ & --- & --- & & $.263\ [.247,.275]$ & --- & --- \\
    \bottomrule
  \end{tabular}
  \end{minipage}
\end{center}

\begin{center}
  \begin{minipage}{\textwidth}
  \centering
  \scriptsize
  \setlength{\tabcolsep}{4pt}
  \renewcommand{\arraystretch}{1.05}
  \captionof{table}{Solvent-held-out evaluation, binary task:
  pooled OOF macro-F1 on pure-solvent records under five-fold
  GroupKFold over the solvent. Intervals are \num{95}\%
  bootstrap intervals that resample whole solvents. $\Delta$
  is peptide plus solvent minus peptide only, on matched
  resamples.}
  \label{tab_supp_solvent_holdout_binary}
  \begin{tabular}{@{}lccccccc@{}}
    \toprule
    & \multicolumn{3}{c}{Narita (\num{1236} records, \num{24} solvents)} & & \multicolumn{3}{c}{Augmented (\num{1331} records, \num{35} solvents)} \\
    \cmidrule(lr){2-4}\cmidrule(lr){6-8}
    Model & Peptide + solvent & Peptide only & $\Delta$ & & Peptide + solvent & Peptide only & $\Delta$ \\
    \midrule
    ChemBERTa-77M & $.807\ [.751,.867]$ & $.810$ & $-.003\ [-.049,+.050]$ & & $.820\ [.764,.876]$ & $.806$ & $+.014\ [-.033,+.065]$ \\
    PeptideCLM-2 & $.809\ [.750,.869]$ & $.796$ & $+.013\ [-.031,+.060]$ & & $.823\ [.767,.878]$ & $.808$ & $+.015\ [-.032,+.068]$ \\
    MoLFormer-XL & $.804\ [.749,.863]$ & $.784$ & $+.020\ [-.031,+.079]$ & & $.826\ [.776,.877]$ & $.791$ & $+.035\ [-.019,+.093]$ \\
    SELFormer & $.806\ [.750,.865]$ & $.800$ & $+.006\ [-.042,+.059]$ & & $.809\ [.752,.864]$ & $.780$ & $+.029\ [-.010,+.070]$ \\
    PepLand & $.808\ [.753,.863]$ & $.801$ & $+.007\ [-.036,+.059]$ & & $.824\ [.770,.879]$ & $.782$ & $+.042\ [-.003,+.089]$ \\
    ESM-2 & $.802\ [.748,.860]$ & $.792$ & $+.010\ [-.038,+.065]$ & & $.819\ [.765,.871]$ & $.785$ & $+.034\ [-.013,+.086]$ \\
    PepBERT & $.816\ [.762,.876]$ & $.801$ & $+.015\ [-.025,+.060]$ & & $.818\ [.755,.877]$ & $.789$ & $+.029\ [-.019,+.078]$ \\
    \addlinespace
    ECFP-XGB & $.717\ [.667,.765]$ & $.731$ & $-.013\ [-.060,+.037]$ & & $.717\ [.663,.763]$ & $.726$ & $-.009\ [-.044,+.026]$ \\
    ECFP+Desc-XGB & $.801\ [.745,.857]$ & $.801$ & $-.000\ [-.044,+.050]$ & & $.810\ [.757,.861]$ & $.798$ & $+.012\ [-.025,+.056]$ \\
    \addlinespace
    Solvent block only & $.483\ [.421,.542]$ & --- & --- & & $.457\ [.397,.499]$ & --- & --- \\
    Chance-majority & $.392\ [.367,.413]$ & --- & --- & & $.394\ [.371,.413]$ & --- & --- \\
    \bottomrule
  \end{tabular}
  \end{minipage}
\end{center}

\FloatBarrier

\appendixparagraph{Mixture-solvent stratification.}{par:supp_followup_audit}
The augmented corpus contains \num{57} mixture observations on \num{23}
parents: \num{48} soluble, one partial, and eight insoluble. The \num{1331}
pure-solvent observations span all \num{84} parents, with class counts
\num{865}, \num{86}, and \num{380}, respectively. Rescoring existing
parent-GroupKFold predictions gives lower mixture point macro-F1 for all nine
learned XGBoost pipelines in both tasks. Hybrid-small binary scores are
\num{0.833} $[0.781,0.880]$ on pure solvents and \num{0.504}
$[0.356,0.726]$ on mixtures. These are descriptive subsets with different
source, chemistry, and class distributions, not a causal test of fraction
averaging. No model is retrained for this stratification.

\appendixsection{Label Sensitivity and Error Diagnostics}{sec:supp_reviewer_diagnostics}

\appendixparagraph{Source-label semantics.}{par:supp_label_semantics}
The Narita source codes describe a staged dissolution test. A denotes complete
room-temperature dissolution; B denotes complete dissolution after heating;
C denotes partial dissolution after heating; D denotes near-insolubility after
heating. The source protocol used a nominal loading of \SI{10}{mg/mL} and
usually heated to \SI{80}{\celsius}, but some lower-boiling solvents were
assessed at reflux~\citep{narita_1988_hfip}. The curated fields contain
\num{697} A records coded at \SI{25}{\celsius}, \num{139} B records,
\num{82} C records, and \num{366} D records coded at \SI{80}{\celsius}.
These harmonized temperatures should not be interpreted as an exact record of
all source-specific reflux conditions. In particular, pooling A and B asks
whether the peptide dissolved in this screening protocol, not whether it was
soluble at room temperature. The four-class sensitivity retains A/B/C/D as
nominal outcomes; the A-only sensitivity treats B/C/D as negative. Patent
records are excluded because they do not use this annotation scheme.

Curated qualitative classes are authoritative. Numerical thresholds are a
fallback only for records without a qualitative label, and lower bounds are
not exact solubility measurements. Neither temperature nor source code is a
predictor. The variant projections leave canonical records unchanged.

\begin{center}
\small
\begin{tabular}{@{}lrlr@{}}
\toprule
Source code & Harmonized $T$ ($^\circ$C) & Canonical class & Records \\
\midrule
A & 25 & Soluble & 697 \\
B & 80 & Soluble & 139 \\
C & 80 & Partially soluble & 82 \\
D & 80 & Insoluble & 366 \\
\bottomrule
\end{tabular}
\captionof{table}{Narita source-code, temperature, and class mapping.
Temperatures are harmonized fields; the staged protocol and source-specific
reflux exceptions qualify their interpretation.}
\label{tab_supp_source_labels}
\end{center}

\appendixparagraph{Patent annotations.}{par:supp_patent_labels}
The three process patents report visual appearance rather than a graded code.
Table~\ref{tab_supp_patent_labels} lists every distinct phrase that enters the
benchmark. No phrase maps to different classes in different sources: phrases
denoting a single homogeneous phase map to soluble, phrases denoting a
persistent second phase map to insoluble, and intermediate phrases map to
partially soluble. Every curated row stores this verbatim annotation next to
the harmonized class, so the mapping is auditable.

\begin{center}
\small
\begin{tabular}{@{}llrl@{}}
\toprule
Verbatim annotation & Canonical class & Records & Sources \\
\midrule
\texttt{clear solution}        & Soluble           & 63 & Stealth, Lilly, Janssen \\
\texttt{soluble}               & Soluble           & 10 & Stealth \\
\texttt{clear yellow solution} & Soluble           &  4 & Lilly \\
\texttt{gel}                   & Partially soluble &  3 & Lilly \\
\texttt{hazy solution}         & Partially soluble &  2 & Lilly \\
\texttt{poorly soluble}        & Insoluble         &  9 & Stealth \\
\texttt{slurry}                & Insoluble         &  6 & Lilly, Janssen \\
\texttt{cloudy}                & Insoluble         &  4 & Lilly \\
\texttt{suspension}            & Insoluble         &  3 & Janssen \\
\bottomrule
\end{tabular}
\captionof{table}{Patent appearance annotations and their canonical classes.
Counts are released records and sum to \num{104}.}
\label{tab_supp_patent_labels}
\end{center}

\appendixparagraph{Curation annotations.}{par:supp_curation_notes}
Narita rows also store the curation judgement that produced them, so
ambiguous source cells remain visible after harmonization
(Table~\ref{tab_supp_curation_notes}). The largest category is the shared
solvent column: several source tables print one code for a group of solvents
such as DMF/DMA/NMP, which the build expands into one record per component
solvent carrying the same label. In \num{89} rows the source defines the code
only relative to an unstated reference temperature. A smaller set of cells
prints two codes, or is overridden by a table footnote that distinguishes
individual solvents from the group default.

\begin{center}
\small
\begin{tabular}{@{}lr@{}}
\toprule
Recorded annotation & Records \\
\midrule
Direct transcription, no annotation          & 866 \\
Label shared across a grouped solvent column & 270 \\
Assay temperature not pinned in source       &  89 \\
Footnote overrides the base label            &  28 \\
Printed cell carries two codes               &  23 \\
Other curation note                          &   8 \\
\bottomrule
\end{tabular}
\captionof{table}{Curation annotations recorded on the \num{1284} Narita
records.}
\label{tab_supp_curation_notes}
\end{center}

\appendixparagraph{Matched reruns.}{par:supp_label_reruns}
The sensitivity study reruns all seven encoders, both learned chemistry
baselines, and a solvent-only control with the same five parent-sequence folds,
validation rotation, eight hyperparameter trials, seven ensemble seeds, and
solvent features for all four label projections. The original ordinal and
binary projections are rerun in the same software environment as the new
projections. These matched reruns are distinct from the archived headline
experiment; differences between archived and rerun scores are not attributed
to label changes. PeptideCLM-2 is explicitly the hybrid-small checkpoint in
Table~\ref{tab_supp_revisions}, not the generic adapter's MLM-base default.
Each result preserves record IDs, fold membership, feature and dataset hashes,
class order, and raw probabilities. Four-class and three-class macro-F1
magnitudes are not directly comparable because the target changes.

\begin{center}
\scriptsize
\begin{tabular}{lll}
\toprule
Model & Macro-F1 [95\% CI] & $\Delta$ vs ECFP+Desc [95\% CI] \\
\midrule
ChemBERTa & 0.568 [0.488, 0.638] & -0.059 [-0.134, +0.011] \\
ESM-2 & 0.605 [0.533, 0.672] & -0.022 [-0.099, +0.056] \\
ECFP+Desc-XGB & 0.627 [0.557, 0.698] & +0.000 [+0.000, +0.000] \\
MoLFormer & 0.585 [0.513, 0.652] & -0.042 [-0.122, +0.024] \\
ECFP-XGB & 0.521 [0.455, 0.588] & -0.106 [-0.173, -0.041] \\
PepBERT & 0.585 [0.513, 0.658] & -0.042 [-0.122, +0.034] \\
PepLand & 0.586 [0.518, 0.654] & -0.041 [-0.098, +0.011] \\
PeptideCLM-2 & 0.607 [0.540, 0.672] & -0.020 [-0.080, +0.036] \\
SELFormer & 0.514 [0.448, 0.583] & -0.113 [-0.165, -0.057] \\
Solvent-only & 0.421 [0.372, 0.460] & -0.206 [-0.292, -0.128] \\
Training majority & 0.263 [0.241, 0.283] & -0.364 [-0.437, -0.289] \\
\bottomrule
\end{tabular}
\captionof{table}{Narita peptide-GroupKFold: ordinal. Matched reruns; paired differences use 1000 parent-cluster draws, seed 0. Intervals are comparison-wise, without multiplicity adjustment.}
\end{center}

\begin{center}
\scriptsize
\begin{tabular}{lll}
\toprule
Model & Macro-F1 [95\% CI] & $\Delta$ vs ECFP+Desc [95\% CI] \\
\midrule
ChemBERTa & 0.766 [0.706, 0.815] & -0.046 [-0.103, +0.009] \\
ESM-2 & 0.775 [0.721, 0.821] & -0.037 [-0.104, +0.034] \\
ECFP+Desc-XGB & 0.812 [0.752, 0.863] & +0.000 [+0.000, +0.000] \\
MoLFormer & 0.745 [0.662, 0.810] & -0.067 [-0.150, +0.005] \\
ECFP-XGB & 0.700 [0.625, 0.768] & -0.112 [-0.187, -0.040] \\
PepBERT & 0.722 [0.642, 0.785] & -0.089 [-0.159, -0.018] \\
PepLand & 0.793 [0.732, 0.851] & -0.019 [-0.059, +0.020] \\
PeptideCLM-2 & 0.849 [0.793, 0.894] & +0.037 [-0.012, +0.088] \\
SELFormer & 0.680 [0.612, 0.737] & -0.131 [-0.187, -0.071] \\
Solvent-only & 0.620 [0.581, 0.655] & -0.192 [-0.258, -0.123] \\
Training majority & 0.394 [0.361, 0.425] & -0.417 [-0.476, -0.346] \\
\bottomrule
\end{tabular}
\captionof{table}{Narita peptide-GroupKFold: binary. Matched reruns; paired differences use 1000 parent-cluster draws, seed 0. Intervals are comparison-wise, without multiplicity adjustment.}
\end{center}

\begin{center}
\scriptsize
\begin{tabular}{lll}
\toprule
Model & Macro-F1 [95\% CI] & $\Delta$ vs ECFP+Desc [95\% CI] \\
\midrule
ChemBERTa & 0.499 [0.425, 0.567] & -0.028 [-0.076, +0.018] \\
ESM-2 & 0.500 [0.426, 0.558] & -0.027 [-0.082, +0.029] \\
ECFP+Desc-XGB & 0.527 [0.447, 0.602] & +0.000 [+0.000, +0.000] \\
MoLFormer & 0.481 [0.405, 0.556] & -0.046 [-0.110, +0.005] \\
ECFP-XGB & 0.435 [0.360, 0.517] & -0.092 [-0.145, -0.039] \\
PepBERT & 0.466 [0.392, 0.539] & -0.061 [-0.116, -0.013] \\
PepLand & 0.510 [0.439, 0.583] & -0.017 [-0.060, +0.032] \\
PeptideCLM-2 & 0.513 [0.442, 0.582] & -0.014 [-0.055, +0.026] \\
SELFormer & 0.428 [0.358, 0.494] & -0.099 [-0.138, -0.054] \\
Solvent-only & 0.356 [0.319, 0.391] & -0.171 [-0.241, -0.101] \\
Training majority & 0.176 [0.157, 0.193] & -0.351 [-0.429, -0.271] \\
\bottomrule
\end{tabular}
\captionof{table}{Narita peptide-GroupKFold: four-class. Matched reruns; paired differences use 1000 parent-cluster draws, seed 0. Intervals are comparison-wise, without multiplicity adjustment.}
\end{center}

\begin{center}
\scriptsize
\begin{tabular}{lll}
\toprule
Model & Macro-F1 [95\% CI] & $\Delta$ vs ECFP+Desc [95\% CI] \\
\midrule
ChemBERTa & 0.775 [0.724, 0.820] & -0.027 [-0.073, +0.019] \\
ESM-2 & 0.806 [0.752, 0.850] & +0.005 [-0.032, +0.042] \\
ECFP+Desc-XGB & 0.801 [0.747, 0.846] & +0.000 [+0.000, +0.000] \\
MoLFormer & 0.763 [0.702, 0.819] & -0.038 [-0.093, +0.016] \\
ECFP-XGB & 0.730 [0.668, 0.791] & -0.071 [-0.140, -0.004] \\
PepBERT & 0.774 [0.712, 0.825] & -0.028 [-0.099, +0.037] \\
PepLand & 0.824 [0.775, 0.867] & +0.022 [-0.009, +0.054] \\
PeptideCLM-2 & 0.830 [0.784, 0.874] & +0.029 [-0.004, +0.064] \\
SELFormer & 0.741 [0.681, 0.790] & -0.061 [-0.120, +0.003] \\
Solvent-only & 0.646 [0.607, 0.687] & -0.156 [-0.208, -0.095] \\
Training majority & 0.352 [0.314, 0.387] & -0.450 [-0.512, -0.375] \\
\bottomrule
\end{tabular}
\captionof{table}{Narita peptide-GroupKFold: a-only. Matched reruns; paired differences use 1000 parent-cluster draws, seed 0. Intervals are comparison-wise, without multiplicity adjustment.}
\end{center}

\begin{figure}[htbp]
  \centering
  \includegraphics[width=\linewidth]{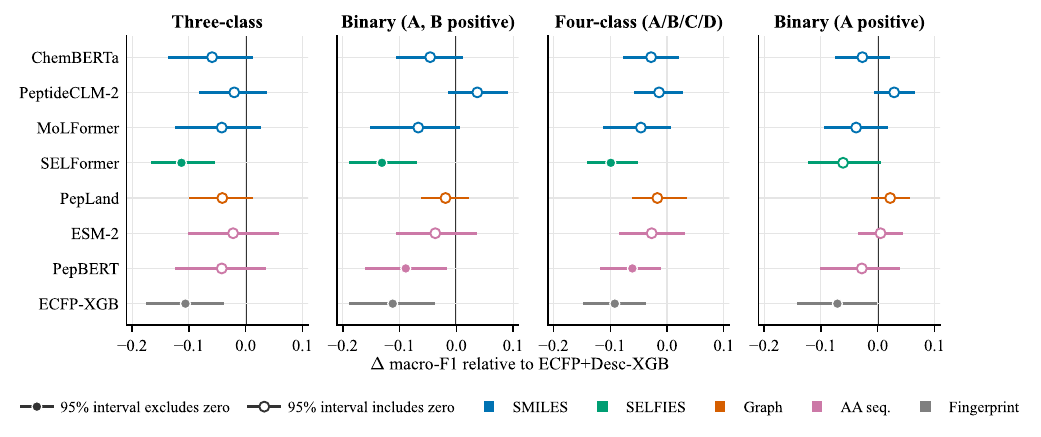}
  \caption{Paired macro-F1 differences from ECFP+Desc-XGB under four label
  projections of the Narita corpus, from the matched peptide-GroupKFold
  reruns. Bars are paired \num{95}\% cluster-bootstrap intervals; filled
  markers have intervals that exclude zero, and the vertical line marks no
  difference. Colors denote representation families, with the ECFP-XGB
  fingerprint baseline in gray.}
  \label{fig:supp_label_sensitivity}
\end{figure}

Figure~\ref{fig:supp_label_sensitivity} plots the paired differences from
these tables. No encoder has a paired interval above zero under any
projection. Intervals below zero belong to SELFormer under the three-class,
binary, and four-class targets and to PepBERT under the binary and four-class
targets; under the A-only target every encoder interval includes zero. The
point leader is unchanged within each task type: ECFP+Desc-XGB for the three-
and four-class targets and PeptideCLM-2 for both binary targets.

\FloatBarrier

\appendixparagraph{Diagnostic definitions.}{par:supp_diagnostic_definitions}
The classifier uses nominal multiclass training even though the three target
classes are ordered. At evaluation, insoluble/partial/soluble are coded 0/1/2
for quadratic-weighted kappa and mean absolute error (MAE). A two-class-step
mistake therefore contributes twice as much MAE as an adjacent-class mistake.
Precision, recall, and F1 use zero for undefined classwise ratios. Risk rates
with a zero denominator and undefined kappa are unavailable, not zero; the
machine-readable results record valid bootstrap counts. Confidence intervals
resample whole parent-sequence or scaffold clusters, as appropriate, using
\num{1000} draws and seed \num{0}. They quantify sampling variability under
the observed dataset and do not incorporate protocol or source-selection bias.

False-soluble FPR divides false-soluble predictions by all truly non-soluble
observations. False-soluble fraction divides the same numerator by all
predictions of soluble. In the three-class task, both insoluble and partial
truths count as non-soluble; confusion rows distinguish the severe
insoluble-to-soluble error from the adjacent partial-to-soluble error. The tables
below cover the primary peptide-GroupKFold split; they use the archived valid
cells and separately regenerated MoLFormer
predictions, because the original MoLFormer embedding cache contained invalid
values. The embedding pipeline now rejects non-finite values before caching
or scoring.

\begin{figure}[htbp]
  \centering
  \includegraphics[width=\linewidth]{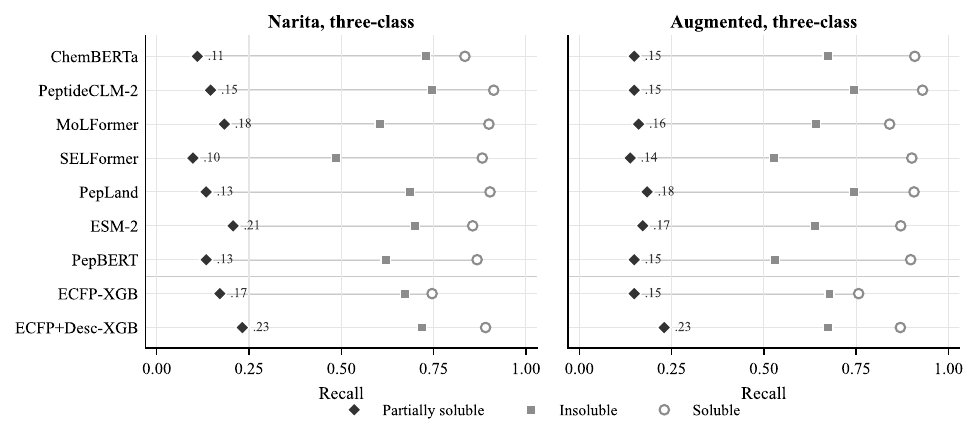}
  \caption{Per-class recall on the three-class task under peptide-GroupKFold.
  Diamonds mark the partially soluble class, with its recall printed beside the
  marker; squares and open circles mark the insoluble and soluble classes.
  Values are those of the classwise tables that follow.}
  \label{fig:supp_classwise_recall}
\end{figure}

Figure~\ref{fig:supp_classwise_recall} summarizes per-class recall under
peptide-GroupKFold ahead of the full tables. Across the nine learned
pipelines, recall of partially soluble observations ranges from \num{0.098}
to \num{0.232} on the Narita corpus and from \num{0.138} to \num{0.230} on
the augmented corpus, against \num{0.746}--\num{0.930} for soluble and
\num{0.486}--\num{0.746} for insoluble observations. The intermediate class
is the weakest for every pipeline.

\FloatBarrier

\appendixparagraph{Diagnostic tables.}{par:supp_diagnostic_tables}
For each corpus, the three tables below give binary and three-class point
estimates with cluster intervals, then classwise diagnostics and confusion
rows.

\begin{center}
\scriptsize
\begin{tabular}{llll}
\toprule
Model & Macro-F1 & False-soluble FPR & False-soluble fraction \\
\midrule
Chance-majority & 0.397 [0.364, 0.425] & 1.000 [1.000, 1.000] & 0.342 [0.260, 0.429] \\
ChemBERTa & 0.786 [0.737, 0.832] & 0.337 [0.237, 0.447] & 0.164 [0.104, 0.233] \\
ESM-2 & 0.741 [0.668, 0.803] & 0.377 [0.265, 0.515] & 0.188 [0.123, 0.259] \\
ECFP+Desc-XGB & 0.785 [0.724, 0.838] & 0.278 [0.169, 0.389] & 0.145 [0.080, 0.226] \\
MoLFormer & 0.748 [0.689, 0.803] & 0.339 [0.239, 0.435] & 0.175 [0.109, 0.254] \\
ECFP-XGB & 0.718 [0.647, 0.781] & 0.309 [0.191, 0.438] & 0.174 [0.105, 0.265] \\
PepBERT & 0.718 [0.662, 0.769] & 0.463 [0.351, 0.569] & 0.215 [0.143, 0.298] \\
PepLand & 0.816 [0.772, 0.859] & 0.293 [0.209, 0.373] & 0.144 [0.093, 0.207] \\
PeptideCLM-2 & 0.824 [0.773, 0.871] & 0.272 [0.167, 0.382] & 0.135 [0.077, 0.201] \\
SELFormer & 0.701 [0.625, 0.771] & 0.451 [0.293, 0.604] & 0.218 [0.135, 0.311] \\
\bottomrule
\end{tabular}
\captionof{table}{Augmented, groupkfold, binary: point estimates and 95\% cluster intervals. MAE is in class steps.}
\end{center}

\begin{center}
\scriptsize
\begin{tabular}{llllll}
\toprule
Model & Macro-F1 & False-soluble FPR & False-soluble fraction & $\kappa_w$ & MAE \\
\midrule
Chance-majority & 0.265 [0.242, 0.284] & 1.000 [1.000, 1.000] & 0.342 [0.260, 0.429] & 0.000 [0.000, 0.000] & 0.622 [0.467, 0.785] \\
ChemBERTa & 0.599 [0.538, 0.662] & 0.383 [0.268, 0.507] & 0.180 [0.118, 0.249] & 0.597 [0.483, 0.700] & 0.345 [0.255, 0.440] \\
ESM-2 & 0.579 [0.509, 0.648] & 0.385 [0.273, 0.511] & 0.187 [0.119, 0.264] & 0.526 [0.377, 0.663] & 0.409 [0.297, 0.539] \\
ECFP+Desc-XGB & 0.609 [0.525, 0.687] & 0.328 [0.200, 0.477] & 0.164 [0.090, 0.262] & 0.562 [0.402, 0.703] & 0.384 [0.265, 0.523] \\
MoLFormer & 0.558 [0.495, 0.616] & 0.368 [0.264, 0.460] & 0.186 [0.114, 0.268] & 0.499 [0.382, 0.609] & 0.440 [0.324, 0.557] \\
ECFP-XGB & 0.521 [0.448, 0.593] & 0.333 [0.206, 0.471] & 0.186 [0.112, 0.282] & 0.450 [0.299, 0.585] & 0.509 [0.391, 0.650] \\
PepBERT & 0.552 [0.482, 0.623] & 0.488 [0.365, 0.593] & 0.221 [0.147, 0.305] & 0.458 [0.338, 0.586] & 0.442 [0.330, 0.555] \\
PepLand & 0.631 [0.571, 0.690] & 0.309 [0.220, 0.404] & 0.151 [0.103, 0.201] & 0.662 [0.567, 0.747] & 0.301 [0.230, 0.378] \\
PeptideCLM-2 & 0.628 [0.564, 0.695] & 0.307 [0.205, 0.413] & 0.147 [0.091, 0.209] & 0.687 [0.583, 0.776] & 0.278 [0.204, 0.355] \\
SELFormer & 0.547 [0.459, 0.634] & 0.501 [0.345, 0.645] & 0.224 [0.141, 0.320] & 0.461 [0.307, 0.608] & 0.437 [0.319, 0.576] \\
\bottomrule
\end{tabular}
\captionof{table}{Augmented, groupkfold, ordinal: point estimates and 95\% cluster intervals. MAE is in class steps.}
\end{center}

\begin{center}
\scriptsize
\begin{tabular}{llrrrrll}
\toprule
Model & True & N & Precision & Recall & F1 & Predicted I / P / S & Row fractions I / P / S \\
\midrule
Chance-majority & I & 388 & 0.000 & 0.000 & 0.000 & 0 / 0 / 388 & 0.000 / 0.000 / 1.000 \\
Chance-majority & P & 87 & 0.000 & 0.000 & 0.000 & 0 / 0 / 87 & 0.000 / 0.000 / 1.000 \\
Chance-majority & S & 913 & 0.658 & 1.000 & 0.794 & 0 / 0 / 913 & 0.000 / 0.000 / 1.000 \\
ChemBERTa & I & 388 & 0.750 & 0.673 & 0.709 & 261 / 4 / 123 & 0.673 / 0.010 / 0.317 \\
ChemBERTa & P & 87 & 0.464 & 0.149 & 0.226 & 15 / 13 / 59 & 0.172 / 0.149 / 0.678 \\
ChemBERTa & S & 913 & 0.820 & 0.909 & 0.862 & 72 / 11 / 830 & 0.079 / 0.012 / 0.909 \\
ESM-2 & I & 388 & 0.663 & 0.639 & 0.651 & 248 / 8 / 132 & 0.639 / 0.021 / 0.340 \\
ESM-2 & P & 87 & 0.417 & 0.172 & 0.244 & 21 / 15 / 51 & 0.241 / 0.172 / 0.586 \\
ESM-2 & S & 913 & 0.813 & 0.871 & 0.841 & 105 / 13 / 795 & 0.115 / 0.014 / 0.871 \\
ECFP+Desc-XGB & I & 388 & 0.665 & 0.675 & 0.670 & 262 / 12 / 114 & 0.675 / 0.031 / 0.294 \\
ECFP+Desc-XGB & P & 87 & 0.455 & 0.230 & 0.305 & 25 / 20 / 42 & 0.287 / 0.230 / 0.483 \\
ECFP+Desc-XGB & S & 913 & 0.836 & 0.870 & 0.852 & 107 / 12 / 794 & 0.117 / 0.013 / 0.870 \\
MoLFormer & I & 388 & 0.621 & 0.642 & 0.631 & 249 / 11 / 128 & 0.642 / 0.028 / 0.330 \\
MoLFormer & P & 87 & 0.318 & 0.161 & 0.214 & 26 / 14 / 47 & 0.299 / 0.161 / 0.540 \\
MoLFormer & S & 913 & 0.814 & 0.841 & 0.828 & 126 / 19 / 768 & 0.138 / 0.021 / 0.841 \\
ECFP-XGB & I & 388 & 0.566 & 0.678 & 0.617 & 263 / 13 / 112 & 0.678 / 0.034 / 0.289 \\
ECFP-XGB & P & 87 & 0.176 & 0.149 & 0.161 & 28 / 13 / 46 & 0.322 / 0.149 / 0.529 \\
ECFP-XGB & S & 913 & 0.814 & 0.757 & 0.784 & 174 / 48 / 691 & 0.191 / 0.053 / 0.757 \\
PepBERT & I & 388 & 0.660 & 0.531 & 0.589 & 206 / 2 / 180 & 0.531 / 0.005 / 0.464 \\
PepBERT & P & 87 & 0.542 & 0.149 & 0.234 & 22 / 13 / 52 & 0.253 / 0.149 / 0.598 \\
PepBERT & S & 913 & 0.779 & 0.898 & 0.835 & 84 / 9 / 820 & 0.092 / 0.010 / 0.898 \\
PepLand & I & 388 & 0.769 & 0.745 & 0.757 & 289 / 10 / 89 & 0.745 / 0.026 / 0.229 \\
PepLand & P & 87 & 0.432 & 0.184 & 0.258 & 13 / 16 / 58 & 0.149 / 0.184 / 0.667 \\
PepLand & S & 913 & 0.849 & 0.907 & 0.877 & 74 / 11 / 828 & 0.081 / 0.012 / 0.907 \\
PeptideCLM-2 & I & 388 & 0.790 & 0.745 & 0.767 & 289 / 6 / 93 & 0.745 / 0.015 / 0.240 \\
PeptideCLM-2 & P & 87 & 0.481 & 0.149 & 0.228 & 21 / 13 / 53 & 0.241 / 0.149 / 0.609 \\
PeptideCLM-2 & S & 913 & 0.853 & 0.930 & 0.890 & 56 / 8 / 849 & 0.061 / 0.009 / 0.930 \\
SELFormer & I & 388 & 0.681 & 0.528 & 0.595 & 205 / 2 / 181 & 0.528 / 0.005 / 0.466 \\
SELFormer & P & 87 & 0.462 & 0.138 & 0.212 & 18 / 12 / 57 & 0.207 / 0.138 / 0.655 \\
SELFormer & S & 913 & 0.776 & 0.901 & 0.834 & 78 / 12 / 823 & 0.085 / 0.013 / 0.901 \\
\bottomrule
\end{tabular}
\captionof{table}{Augmented, groupkfold: classwise diagnostics and confusion rows. I = insoluble, P = partially soluble, S = soluble.}
\end{center}

\begin{center}
\scriptsize
\begin{tabular}{llll}
\toprule
Model & Macro-F1 & False-soluble FPR & False-soluble fraction \\
\midrule
Chance-majority & 0.394 [0.361, 0.425] & 1.000 [1.000, 1.000] & 0.349 [0.261, 0.436] \\
ChemBERTa & 0.765 [0.702, 0.815] & 0.299 [0.187, 0.419] & 0.162 [0.095, 0.244] \\
ESM-2 & 0.797 [0.747, 0.838] & 0.250 [0.151, 0.354] & 0.136 [0.077, 0.207] \\
ECFP+Desc-XGB & 0.812 [0.752, 0.863] & 0.252 [0.159, 0.340] & 0.134 [0.073, 0.207] \\
MoLFormer & 0.745 [0.662, 0.810] & 0.397 [0.252, 0.548] & 0.196 [0.109, 0.295] \\
ECFP-XGB & 0.700 [0.625, 0.768] & 0.310 [0.188, 0.440] & 0.185 [0.100, 0.290] \\
PepBERT & 0.748 [0.688, 0.800] & 0.333 [0.223, 0.448] & 0.177 [0.105, 0.260] \\
PepLand & 0.791 [0.731, 0.848] & 0.321 [0.203, 0.434] & 0.162 [0.096, 0.245] \\
PeptideCLM-2 & 0.843 [0.788, 0.888] & 0.243 [0.137, 0.371] & 0.125 [0.065, 0.200] \\
SELFormer & 0.675 [0.603, 0.732] & 0.504 [0.375, 0.625] & 0.243 [0.155, 0.342] \\
\bottomrule
\end{tabular}
\captionof{table}{Narita, groupkfold, binary: point estimates and 95\% cluster intervals. MAE is in class steps.}
\end{center}

\begin{center}
\scriptsize
\begin{tabular}{llllll}
\toprule
Model & Macro-F1 & False-soluble FPR & False-soluble fraction & $\kappa_w$ & MAE \\
\midrule
Chance-majority & 0.263 [0.241, 0.283] & 1.000 [1.000, 1.000] & 0.349 [0.261, 0.436] & 0.000 [0.000, 0.000] & 0.634 [0.468, 0.798] \\
ChemBERTa & 0.561 [0.487, 0.633] & 0.324 [0.213, 0.460] & 0.172 [0.103, 0.258] & 0.546 [0.391, 0.671] & 0.414 [0.306, 0.539] \\
ESM-2 & 0.603 [0.529, 0.670] & 0.304 [0.187, 0.424] & 0.160 [0.095, 0.242] & 0.561 [0.439, 0.672] & 0.394 [0.288, 0.510] \\
ECFP+Desc-XGB & 0.627 [0.557, 0.698] & 0.270 [0.177, 0.359] & 0.140 [0.076, 0.217] & 0.639 [0.529, 0.736] & 0.328 [0.235, 0.432] \\
MoLFormer & 0.585 [0.513, 0.652] & 0.404 [0.266, 0.547] & 0.194 [0.108, 0.291] & 0.537 [0.375, 0.667] & 0.394 [0.279, 0.530] \\
ECFP-XGB & 0.521 [0.455, 0.588] & 0.315 [0.199, 0.433] & 0.184 [0.102, 0.285] & 0.445 [0.299, 0.578] & 0.520 [0.397, 0.668] \\
PepBERT & 0.558 [0.494, 0.625] & 0.413 [0.311, 0.507] & 0.203 [0.130, 0.288] & 0.500 [0.383, 0.611] & 0.432 [0.319, 0.545] \\
PepLand & 0.586 [0.518, 0.655] & 0.328 [0.207, 0.457] & 0.163 [0.095, 0.252] & 0.624 [0.488, 0.737] & 0.337 [0.241, 0.455] \\
PeptideCLM-2 & 0.614 [0.543, 0.678] & 0.270 [0.164, 0.397] & 0.137 [0.077, 0.210] & 0.677 [0.554, 0.774] & 0.297 [0.216, 0.390] \\
SELFormer & 0.506 [0.435, 0.578] & 0.545 [0.421, 0.661] & 0.249 [0.157, 0.345] & 0.391 [0.265, 0.513] & 0.497 [0.373, 0.619] \\
\bottomrule
\end{tabular}
\captionof{table}{Narita, groupkfold, ordinal: point estimates and 95\% cluster intervals. MAE is in class steps.}
\end{center}

\begin{center}
\scriptsize
\begin{tabular}{llrrrrll}
\toprule
Model & True & N & Precision & Recall & F1 & Predicted I / P / S & Row fractions I / P / S \\
\midrule
Chance-majority & I & 366 & 0.000 & 0.000 & 0.000 & 0 / 0 / 366 & 0.000 / 0.000 / 1.000 \\
Chance-majority & P & 82 & 0.000 & 0.000 & 0.000 & 0 / 0 / 82 & 0.000 / 0.000 / 1.000 \\
Chance-majority & S & 836 & 0.651 & 1.000 & 0.789 & 0 / 0 / 836 & 0.000 / 0.000 / 1.000 \\
ChemBERTa & I & 366 & 0.640 & 0.730 & 0.682 & 267 / 6 / 93 & 0.730 / 0.016 / 0.254 \\
ChemBERTa & P & 82 & 0.375 & 0.110 & 0.170 & 21 / 9 / 52 & 0.256 / 0.110 / 0.634 \\
ChemBERTa & S & 836 & 0.828 & 0.835 & 0.831 & 129 / 9 / 698 & 0.154 / 0.011 / 0.835 \\
ESM-2 & I & 366 & 0.646 & 0.699 & 0.672 & 256 / 7 / 103 & 0.699 / 0.019 / 0.281 \\
ESM-2 & P & 82 & 0.472 & 0.207 & 0.288 & 32 / 17 / 33 & 0.390 / 0.207 / 0.402 \\
ESM-2 & S & 836 & 0.840 & 0.856 & 0.848 & 108 / 12 / 716 & 0.129 / 0.014 / 0.856 \\
ECFP+Desc-XGB & I & 366 & 0.713 & 0.719 & 0.716 & 263 / 18 / 85 & 0.719 / 0.049 / 0.232 \\
ECFP+Desc-XGB & P & 82 & 0.388 & 0.232 & 0.290 & 27 / 19 / 36 & 0.329 / 0.232 / 0.439 \\
ECFP+Desc-XGB & S & 836 & 0.860 & 0.891 & 0.875 & 79 / 12 / 745 & 0.094 / 0.014 / 0.891 \\
MoLFormer & I & 366 & 0.697 & 0.604 & 0.647 & 221 / 11 / 134 & 0.604 / 0.030 / 0.366 \\
MoLFormer & P & 82 & 0.441 & 0.183 & 0.259 & 20 / 15 / 47 & 0.244 / 0.183 / 0.573 \\
MoLFormer & S & 836 & 0.806 & 0.900 & 0.850 & 76 / 8 / 752 & 0.091 / 0.010 / 0.900 \\
ECFP-XGB & I & 366 & 0.558 & 0.672 & 0.610 & 246 / 16 / 104 & 0.672 / 0.044 / 0.284 \\
ECFP-XGB & P & 82 & 0.179 & 0.171 & 0.175 & 31 / 14 / 37 & 0.378 / 0.171 / 0.451 \\
ECFP-XGB & S & 836 & 0.816 & 0.746 & 0.780 & 164 / 48 / 624 & 0.196 / 0.057 / 0.746 \\
PepBERT & I & 366 & 0.652 & 0.620 & 0.636 & 227 / 3 / 136 & 0.620 / 0.008 / 0.372 \\
PepBERT & P & 82 & 0.440 & 0.134 & 0.206 & 22 / 11 / 49 & 0.268 / 0.134 / 0.598 \\
PepBERT & S & 836 & 0.797 & 0.868 & 0.831 & 99 / 11 / 726 & 0.118 / 0.013 / 0.868 \\
PepLand & I & 366 & 0.736 & 0.686 & 0.710 & 251 / 17 / 98 & 0.686 / 0.046 / 0.268 \\
PepLand & P & 82 & 0.268 & 0.134 & 0.179 & 22 / 11 / 49 & 0.268 / 0.134 / 0.598 \\
PepLand & S & 836 & 0.837 & 0.903 & 0.869 & 68 / 13 / 755 & 0.081 / 0.016 / 0.903 \\
PeptideCLM-2 & I & 366 & 0.744 & 0.746 & 0.745 & 273 / 12 / 81 & 0.746 / 0.033 / 0.221 \\
PeptideCLM-2 & P & 82 & 0.364 & 0.146 & 0.209 & 30 / 12 / 40 & 0.366 / 0.146 / 0.488 \\
PeptideCLM-2 & S & 836 & 0.863 & 0.913 & 0.887 & 64 / 9 / 763 & 0.077 / 0.011 / 0.913 \\
SELFormer & I & 366 & 0.625 & 0.486 & 0.547 & 178 / 2 / 186 & 0.486 / 0.005 / 0.508 \\
SELFormer & P & 82 & 0.444 & 0.098 & 0.160 & 16 / 8 / 58 & 0.195 / 0.098 / 0.707 \\
SELFormer & S & 836 & 0.751 & 0.882 & 0.811 & 91 / 8 / 737 & 0.109 / 0.010 / 0.882 \\
\bottomrule
\end{tabular}
\captionof{table}{Narita, groupkfold: classwise diagnostics and confusion rows. I = insoluble, P = partially soluble, S = soluble.}
\end{center}

\appendixparagraph{Where errors concentrate.}{par:supp_error_strata}
Table~\ref{tab_supp_error_strata} locates the errors of PeptideCLM-2 on the
principal endpoint, the augmented three-class task under peptide-GroupKFold,
by stratifying its saved out-of-fold predictions; no model is retrained.
Overall accuracy is \num{82.9}\%. The partially-soluble class carries most of
the error: \num{13} of \num{87} partial records are recovered, \num{53} are
predicted soluble, and \num{21} insoluble. Errors are also asymmetric toward
soluble: \num{93} insoluble records are predicted soluble against \num{56}
soluble records predicted insoluble, which is the costlier direction for
screening. All \num{12} aqueous and aqueous-mixture records, which enter only
through the patents, are misclassified. Because the evaluation holds out
peptides rather than solvent families, this indicates poor performance on a
small subset and does not establish failure on unseen solvents. Among
C-terminal groups the amide has the highest error rate, \num{0.469} on
\num{32} records, and error is not monotone in peptide length. These strata
are descriptive and overlap with source and class composition.

\begin{center}
\small
\begin{minipage}[t]{0.46\textwidth}
\centering
\begin{tabular}[t]{@{}lrr@{}}
\toprule
Stratum & Records & Error rate \\
\midrule
\multicolumn{3}{@{}l}{\textit{Solvent family}} \\
Polar aprotic & 480 & .179 \\
Other         & 265 & .196 \\
Protic        & 237 & .114 \\
Chlorinated   & 160 & .137 \\
Ether         &  91 & .132 \\
Ester         &  88 & .182 \\
Aromatic      &  55 & .182 \\
Aqueous and aqueous mixtures & 12 & 1.000 \\
\addlinespace
\multicolumn{3}{@{}l}{\textit{Curated class}} \\
Soluble           & 913 & .070 \\
Insoluble         & 388 & .255 \\
Partially soluble &  87 & .851 \\
\bottomrule
\end{tabular}
\end{minipage}
\hfill
\begin{minipage}[t]{0.46\textwidth}
\centering
\begin{tabular}[t]{@{}lrr@{}}
\toprule
Stratum & Records & Error rate \\
\midrule
\multicolumn{3}{@{}l}{\textit{C-terminal group}} \\
OBzl      & 962 & .160 \\
OPac      & 207 & .198 \\
OH        & 111 & .171 \\
COOH      &  48 & .083 \\
NH$_2$    &  32 & .469 \\
Other     &  28 & .143 \\
\addlinespace
\multicolumn{3}{@{}l}{\textit{Peptide length (residues)}} \\
$\leq$7   & 630 & .171 \\
8--13     & 516 & .194 \\
14--19    &  89 & .135 \\
20--31    &  30 & .233 \\
$\geq$32  & 123 & .081 \\
\bottomrule
\end{tabular}
\end{minipage}
\captionof{table}{Three-class error rate of PeptideCLM-2 by stratum on the
augmented corpus under peptide-GroupKFold. Each block partitions all
\num{1388} records; strata with fewer than \num{30} records are pooled into
the last row of a block.}
\label{tab_supp_error_strata}
\end{center}

\appendixsection{Pretraining Overlap and Adaptation}{sec:supp_overlap_scope}

\appendixparagraph{Bounded pretraining audit.}{par:supp_overlap}
We compared the \num{101} protected structures and \num{84} parent sequences
with two accessible released pretraining corpora. PeptideCLM-2 data revision
\texttt{d9c59cfdc276467aed0da7fce67e352c13f7a9d8} contains
\num{117703297} training rows and \num{205031} held-out rows. A complete
column-projected scan queried the original and RDKit-canonical isomeric SMILES
strings of each benchmark structure. Fifteen structures matched training rows;
none matched the held-out file. This is a lower bound on structural overlap:
alternative SMILES encodings, salts, and connectivity-only matches were not
exhaustively checked. A string nonmatch is not proof of molecular absence.
The released data version is identified separately from the model revision;
we cannot establish which examples were actually sampled during checkpoint
training from the release alone~\citep{peptideclm2_data}.

For PepBERT, we scanned all \num{2349456} reference sequences in the released
short-sequence UniRef90 corpus, revision
\texttt{2b27854172385cabdf76baef8696b53ec9acf3cc}. None of the \num{65}
fully canonical benchmark parent sequences matched an entire reference
sequence. Nineteen parents with noncanonical residues were excluded from this
identity check; replacing residues with X would not establish chemical
identity. We did not test substring occurrence in longer proteins or sequence
homology~\citep{pepbert_data}. Neither audit tests exposure to solubility
labels. Structural exposure alone is not evidence of supervised-label leakage.

\begin{center}
\scriptsize
\begin{tabular}{@{}lp{5.0cm}p{6.0cm}@{}}
\toprule
Encoder & Reported pretraining source & Audit coverage \\
\midrule
ChemBERTa & PubChem (77M) & Historical membership not checked. \\
PeptideCLM-2 & Released peptide, small-molecule, and lipid data & Complete exact-string scan; partial molecular-identity audit. \\
MoLFormer & ZINC15 and PubChem & Historical membership not checked. \\
SELFormer & ChEMBL30 & Source identified; corpus not scanned in this bounded audit. \\
PepLand & UniProt, CycPeptMPDB, and PDB peptides & Membership of versioned two-stage training sets not checked. \\
ESM-2 & UR50/D 2021\_04 & No historical membership, substring, or homology scan. \\
PepBERT & Released short UniRef90 reference sequences & Exact canonical full-sequence check only. \\
\bottomrule
\end{tabular}
\captionof{table}{Coverage of the pretraining audit. Unchecked entries are
unknown, not evidence of no overlap. Source descriptions follow the model
papers and official release documentation~\citep{ahmad2022chemberta2,
feller2026peptideclm2,ross2022molformer,yuksel2023selformer,
zhang2025pepland,esm_repository,pepbert_data}.}
\end{center}

\appendixparagraph{Descriptive overlap stratification.}{par:supp_overlap_strata}
The fifteen matched structures account for \num{158} augmented-corpus
observations. On the augmented peptide-GroupKFold binary task, PeptideCLM-2
macro-F1 is \num{0.705} on matched observations and \num{0.839} on nonmatches;
ECFP+Desc-XGB scores \num{0.540} and \num{0.813}, respectively. These subsets
differ in chemistry, source, and label distribution and can contain different
protected forms of the same parent sequence. They are not independent groups
or a causal test of pretraining exposure. The direction also changes across
settings: in Narita-only binary evaluation, PeptideCLM-2 scores \num{0.878}
on matches and \num{0.837} on nonmatches. The audit therefore establishes
exact overlap with the released corpus but cannot quantify its contribution
to benchmark scores.

\appendixparagraph{Controlled adaptation protocol.}{par:supp_adaptation}
The frozen comparisons do not determine whether task-specific encoder
adaptation helps. We implemented a separate PeptideCLM-2 hybrid-small study
using the same pooled structure representation and \num{268} solvent features
in two neural conditions: a frozen encoder and a trainable encoder with the
same classification head. The head applies layer normalization to the
concatenated features, followed by a \num{128}-unit linear layer, GELU,
dropout with probability \num{0.1}, and a class-output linear layer.
Both tasks use class-weighted cross-entropy. Solvent scaling and class weights
use training rows only. The completed study uses the augmented corpus, five
parent-disjoint folds, ordinal and binary tasks, and seeds \num{42}--\num{44}.
The folds use the same parent-sequence GroupKFold procedure as the augmented
XGBoost evaluations: fold $i$ is test, fold $(i+1)\bmod5$ is validation, and
the remaining three folds train the model. Narita and patent observations are
pooled before splitting; this is distinct from the source-transfer experiment.
Training, validation, and test sets contain \num{832}--\num{834},
\num{277}--\num{278}, and \num{277}--\num{278} observations, respectively.
AdamW trains for at most \num{30} epochs, with validation-macro-F1 early stopping
after five epochs without improvement. The trainable condition selects an
encoder learning rate from $10^{-5}$ and $3\times10^{-5}$; the shared head uses
$10^{-3}$. Weight decay is \num{0.01} and gradient norms are clipped at one.
The effective batch size is \num{32}, accumulated from batches of eight.
CUDA runs use bfloat16 autocasting with float32 parameters. Each candidate
resets the encoder, head, and optimizer. The complete grid contains \num{90}
candidate fits: \num{30} frozen and \num{60} trainable. Learning-rate selection
uses validation scores only; the two conditions do not receive equal numbers
of candidate fits, since the frozen encoder has no learning rate to tune.
Each fold/seed produces test predictions only after validation selects the
candidate and epoch. We average the three seeds' OOF probabilities before
scoring; paired intervals resample \num{84} parent groups with \num{1000}
draws and seed zero. The complete run contains \num{60} fold/seed/condition
cells and \num{90} candidate fits. It finished in approximately \num{90}
minutes on one A10G, with two independent worker processes after an initial
serial segment. Summed candidate time is \num{2.63} hours, not GPU wall time;
peak allocated tensor memory is \num{1.46} GiB per process.

\begin{center}
\scriptsize
\begin{tabular}{lllll}
\toprule
Task & Encoder & Ensemble macro-F1 [95\% CI] & Seed mean $\pm$ SD & $\Delta$ [95\% CI] \\
\midrule
Ordinal & Frozen & $0.635\ [0.587, 0.683]$ & $0.621 \pm 0.011$ & --- \\
Ordinal & Fine-tuned & $0.650\ [0.602, 0.696]$ & $0.627 \pm 0.029$ & $+0.015\ [-0.011, +0.045]$ \\
Binary & Frozen & $0.852\ [0.810, 0.888]$ & $0.842 \pm 0.009$ & --- \\
Binary & Fine-tuned & $0.859\ [0.817, 0.891]$ & $0.842 \pm 0.013$ & $+0.007\ [-0.016, +0.029]$ \\
\bottomrule
\end{tabular}
\captionof{table}{Controlled PeptideCLM-2 hybrid-small adaptation on the augmented corpus, using five parent-disjoint folds and three seeds. Ensemble scores average OOF probabilities across seeds before taking the argmax. Intervals use 1,000 parent-cluster bootstrap draws; $\Delta$ is fine-tuned minus frozen with paired draws. Seed SD describes variation across three separately scored seeds, not sampling uncertainty. Both conditions use the same neural head; these are separate from the seven-seed XGBoost results.}
\label{tab:supp_adaptation}
\end{center}

Fine-tuning increases point macro-F1 by \num{0.015} for three classes and
\num{0.007} for binary prediction, but both paired intervals include zero.
This bounded experiment neither resolves an adaptation benefit nor establishes
equivalence or a representation ceiling. As a contextual comparison, binary
fine-tuned and frozen-neural predictions exceed the archived ECFP+Desc-XGB
score of \num{0.785}: paired differences are \num{0.073}
$[0.020,0.133]$ and \num{0.067} $[0.017,0.125]$, respectively.
Neither neural condition resolves an improvement over the archived
hybrid-small XGBoost pipeline. These comparisons use aligned observations but
different heads, optimization procedures, software environments, and ensemble
sizes (three versus seven seeds); they do not isolate encoder adaptation.

\appendixsection{Continual Pretraining on Synthetic Protected Peptides}{sec:supp_cpt}

\begin{figure}[htbp]
  \centering
  \includegraphics[width=\linewidth]{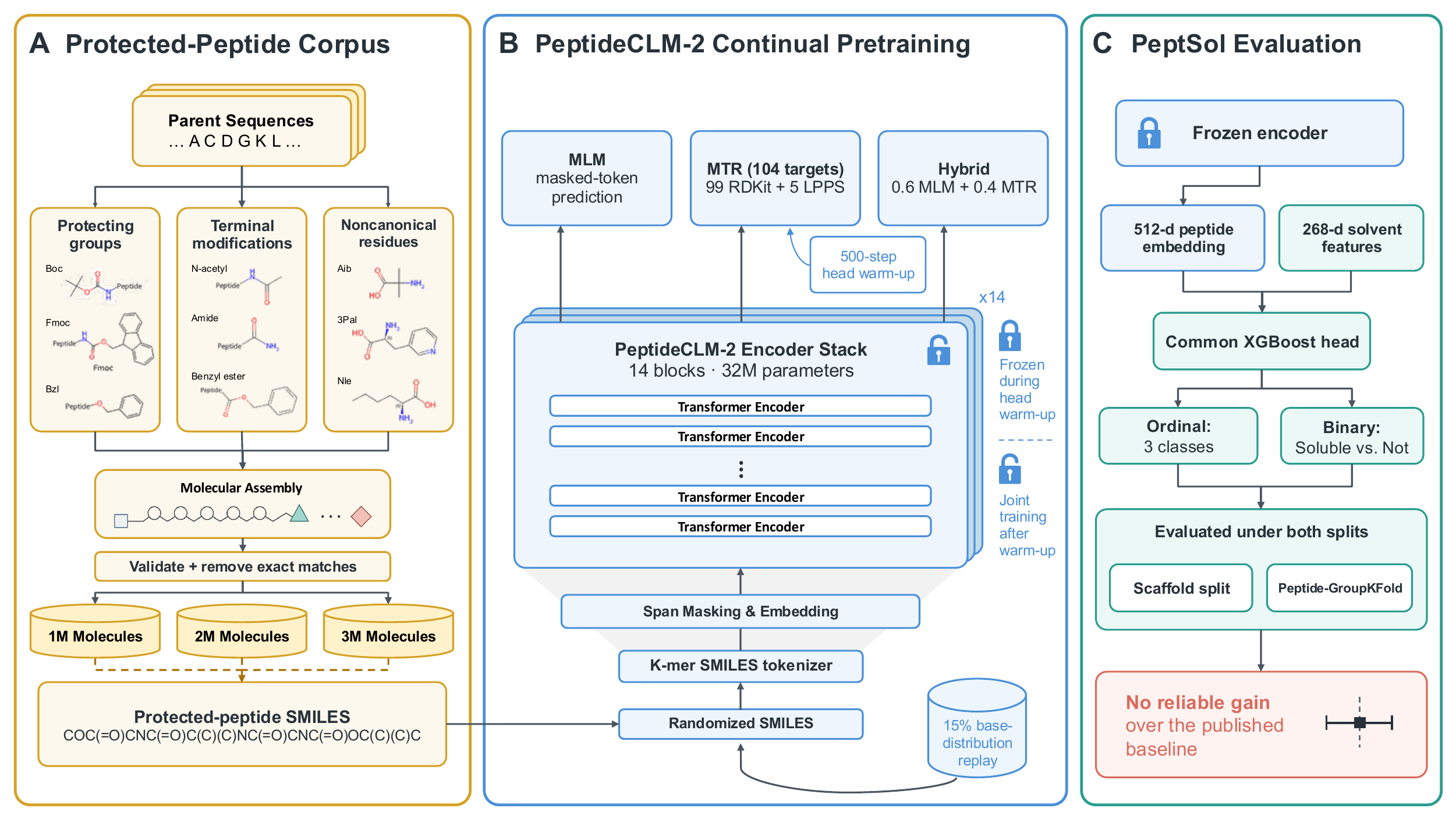}
  \caption{Continual-pretraining pipeline. \textbf{(A)} Parent sequences are
  expanded with protecting groups, terminal modifications, and noncanonical
  residues before exact benchmark matches are removed. A two-million-molecule
  corpus was generated but used in neither CPT training nor downstream
  evaluation; CPT used one and three million molecules, and downstream
  evaluation used only the three-million checkpoints. \textbf{(B)}
  PeptideCLM-2 is continued with MLM, an expanded \num{104}-target MTR
  objective, or their hybrid; MTR heads are warmed up with the encoder frozen,
  and \num{15}\% of each batch replays the base distribution. \textbf{(C)}
  Each adapted encoder is frozen, paired with the shared solvent features
  through the common XGBoost head, and evaluated under both splits.}
  \label{fig:supp_cpt_architecture}
\end{figure}

The main paper evaluates published checkpoints, either frozen or fine-tuned on
the benchmark labels. A third adaptation route is continual pretraining
(CPT): continuing self-supervised training on unlabeled in-domain molecules
before the frozen evaluation~\citep{gururangan2020dapt}. This section reports
a CPT study on synthetic protected peptides, first described in two companion
workshop papers~\citep{lobo2026cpt_ai4mat,lobo2026cpt_icbinb}. Adapted
checkpoints are scored with the downstream protocol of main Table~4, so
their differences from the published references are directly comparable to
the rest of the benchmark. In brief, CPT did not produce a consistent gain.
Of \num{40} checkpoint--setting comparisons, \num{9} have paired intervals
that exclude zero, two positive and seven negative, and the two comparisons
that share an exact warm start point in opposite directions.
Figure~\ref{fig:supp_cpt_architecture} summarizes the pipeline.

\appendixparagraph{Corpus construction.}{par:supp_cpt_corpus}
The corpus generator separates statistical sampling from molecular assembly.
Parent-sequence frequencies are estimated from an external peptide corpus;
protecting groups, terminal modifications, and noncanonical residues are then
sampled from the same chemistry libraries used to parse PeptSol. At least
\num{10}\% of accepted sequences contain one of \num{18} LPPS-compatible
noncanonical residues. The generator assembles an atom-level structure,
rejects invalid molecules, and records randomized SMILES, an InChIKey, and
molecular-property targets. Exact InChIKey matches against the \num{78}
unique protected structures of the Narita corpus are removed, which prevents
exact-molecule leakage from that corpus while retaining domain-level motifs
such as carbamates, benzyl groups, tert-butyl esters, and peptide bonds.
The one- and three-million-molecule corpora were generated independently with
sampler seed \num{0}, and each carries its own training partition, validation
partition, and target-normalization panel.

\appendixparagraph{Objective expansion.}{par:supp_cpt_objectives}
PeptideCLM-2 supports masked-language modelling (MLM) and molecular multi-task
regression (MTR)~\citep{feller2026peptideclm2}. The MTR head predicts the
\num{99} RDKit descriptors of the upstream recipe and five added targets
chosen to expose intermolecular cohesion and the repeated linkage created by
peptide synthesis (Table~\ref{tab_supp_cpt_targets}). The additions remain
molecule-level descriptors; none represents compatibility with a particular
solvent. The published checkpoints do not contain the original MTR-head
parameters, so the \num{104}-output head is Kaiming-initialized and trained
for \num{500} head-only steps with the encoder frozen before joint
optimization. MTR and hybrid CPT therefore combine domain adaptation, target
expansion, and head reinitialization, and these comparisons cannot separate
their effects.

\begin{center}
\small
\begin{tabular}{@{}ll@{}}
\toprule
Added target & Role \\
\midrule
$\delta_D$ & Hansen dispersion contribution \\
$\delta_P$ & Hansen polar contribution \\
$\delta_H$ & Hansen hydrogen-bonding contribution \\
Amide-bond count & Non-aromatic $\mathrm{C(=O){-}N}$ linkages \\
Cohesive energy density & $\delta_D^2+\delta_P^2+\delta_H^2$ \\
\bottomrule
\end{tabular}
\captionof{table}{Five targets appended to the upstream \num{99}-descriptor
MTR panel.}
\label{tab_supp_cpt_targets}
\end{center}

\appendixparagraph{Training matrix.}{par:supp_cpt_training}
Ten PeptideCLM-2-small checkpoints were trained, five configurations at each
corpus size (Table~\ref{tab_supp_cpt_runs}). Objective-matched warm starts
continue each published checkpoint with its own objective; shared MLM warm
starts change the CPT objective while holding the upstream encoder fixed.
The hybrid loss is
$0.6\,\mathcal{L}_{\mathrm{MLM}}+0.4\,\mathcal{L}_{\mathrm{MTR}}$. All runs
use one epoch, batch size \num{16}, training seed \num{0}, gradient clipping
at \num{0.1}, randomized SMILES, and \num{15}\% replay from the base peptide
pretraining distribution. For MTR and hybrid training, replay molecules are
augmented with all \num{104} targets using the normalization panel of the
current corpus; without this, replay rows would supply no MTR gradient. An
MLM-adapted ChemBERTa checkpoint, trained for one epoch on the
three-million-molecule corpus, serves as a second-architecture control. Each
run used one AWS \texttt{g5.2xlarge} worker with a single A10G GPU; the ten
PeptideCLM-2 wall times sum to \num{48}~hours \num{11}~minutes. Each
configuration was trained once, so the results cannot quantify
pretraining-seed variation.

\begin{center}
\small
\begin{tabular}{@{}llcrrrr@{}}
\toprule
& & & \multicolumn{2}{c}{1M molecules} & \multicolumn{2}{c}{3M molecules} \\
\cmidrule(lr){4-5}\cmidrule(lr){6-7}
Warm start & Objective & Weights (MLM, MTR) & Loss & Time & Loss & Time \\
\midrule
Objective matched & MLM    & $(1.0, 0.0)$ & .0578 & 2:22 & .0666 & 7:06 \\
Objective matched & MTR    & $(0.0, 1.0)$ & .0576 & 2:24 & .0090 & 7:13 \\
Objective matched & Hybrid & $(0.6, 0.4)$ & .0835 & 2:26 & .0599 & 7:19 \\
Shared MLM        & MTR    & $(0.0, 1.0)$ & .0707 & 2:24 & .0140 & 7:12 \\
Shared MLM        & Hybrid & $(0.6, 0.4)$ & .0938 & 2:26 & .0685 & 7:19 \\
\bottomrule
\end{tabular}
\captionof{table}{The ten PeptideCLM-2 CPT runs. Loss is the minimum of four
stored validation evaluations and time is single-A10G wall time in
hours:minutes. Losses are convergence diagnostics only: objectives have
different units, and each corpus size has its own validation partition and
target normalization.}
\label{tab_supp_cpt_runs}
\end{center}

\appendixparagraph{Downstream comparison.}{par:supp_cpt_results}
The downstream sweep covers the five three-million-molecule checkpoints:
PeptideCLM-2 MLM, MTR, hybrid, and hybrid with an MLM warm start, plus the
MLM-adapted ChemBERTa. Each encoder is frozen and evaluated under the tasks,
splits, solvent features, XGBoost head, and paired cluster bootstrap of the
main evaluation. Table~\ref{tab_supp_cpt_deltas} reports each checkpoint minus
its published reference: PeptideCLM-2 hybrid-small for the PeptideCLM-2 rows
and ChemBERTa-77M for ChemBERTa, the rows of main Table~4. Only two rows
compare an exact architecture and warm-start pair, ChemBERTa MLM and the
objective-matched PeptideCLM-2 hybrid. The other three PeptideCLM-2 rows also
change the upstream checkpoint and are exploratory.

The two exact comparisons disagree. ChemBERTa CPT gives small positive
estimates under peptide-GroupKFold, one of whose intervals excludes zero
($+0.033$ $[+0.001,+0.070]$ on the Narita binary task). The matched
PeptideCLM-2 hybrid is unresolved on the Narita corpus and negative on the
augmented corpus, at $-0.046$ $[-0.091,-0.001]$ for three classes and
$-0.078$ $[-0.131,-0.034]$ for binary prediction. Across all five
checkpoints and eight settings, two intervals lie above zero, both for
ChemBERTa on the Narita corpus, and seven lie below zero, all for
PeptideCLM-2 checkpoints under peptide-GroupKFold. The outcome is therefore
architecture dependent, not evidence of a reliable CPT benefit, and the
exploratory rows do not support a blanket claim that CPT cannot help. The
intervals describe sampling uncertainty conditional on these checkpoints, not
variation across independent CPT runs. The one-million-molecule checkpoints
were not evaluated downstream, so the study supports neither a positive nor a
negative scaling relationship between corpus size and benchmark performance.

\providecommand{\deltaci}[3]{%
  \shortstack{$#1$\\[-1pt]{\color[HTML]{767676}$[#2,#3]$}}}

\begin{center}
  \begin{minipage}{\textwidth}
  \centering
  \scriptsize
  \setlength{\tabcolsep}{6pt}
  \captionof{table}{CPT-minus-reference pooled OOF macro-F1 with paired
  \num{95}\% cluster-bootstrap intervals, for the five
  three-million-molecule checkpoints. PeptideCLM-2 rows are referenced to
  hybrid-small and ChemBERTa to its published base. Each checkpoint is one
  training run. \textbf{Sc} = scaffold split, \textbf{GK} =
  peptide-GroupKFold, \textbf{O} = ordinal, and \textbf{B} = binary.}
  \label{tab_supp_cpt_deltas}
  \begin{tabular}{@{}lcccc@{}}
    \toprule
    \multicolumn{5}{c}{Narita} \\
    \cmidrule(lr){1-5}
    Checkpoint & Sc-O & Sc-B & GK-O & GK-B \\
    \midrule
    ChemBERTa MLM
      & \deltaci{+.048}{+.003}{+.074} & \deltaci{+.033}{-.011}{+.065}
      & \deltaci{+.017}{-.026}{+.063} & \deltaci{+.033}{+.001}{+.070} \\
    PeptideCLM-2 MLM
      & \deltaci{+.012}{-.035}{+.041} & \deltaci{+.012}{-.058}{+.054}
      & \deltaci{-.021}{-.060}{+.030} & \deltaci{-.053}{-.094}{-.008} \\
    PeptideCLM-2 MTR
      & \deltaci{+.003}{-.029}{+.056} & \deltaci{-.023}{-.071}{+.033}
      & \deltaci{+.007}{-.033}{+.050} & \deltaci{-.063}{-.100}{-.023} \\
    PeptideCLM-2 hybrid
      & \deltaci{-.011}{-.053}{+.030} & \deltaci{-.017}{-.072}{+.024}
      & \deltaci{+.011}{-.027}{+.051} & \deltaci{-.017}{-.045}{+.011} \\
    PeptideCLM-2 hybrid, MLM start
      & \deltaci{+.026}{-.008}{+.062} & \deltaci{-.011}{-.073}{+.020}
      & \deltaci{-.007}{-.037}{+.019} & \deltaci{-.022}{-.053}{+.005} \\
    \bottomrule
  \end{tabular}

  \vspace{6pt}

  \begin{tabular}{@{}lcccc@{}}
    \toprule
    \multicolumn{5}{c}{Augmented} \\
    \cmidrule(lr){1-5}
    Checkpoint & Sc-O & Sc-B & GK-O & GK-B \\
    \midrule
    ChemBERTa MLM
      & \deltaci{-.010}{-.061}{+.018} & \deltaci{+.004}{-.028}{+.029}
      & \deltaci{+.020}{-.002}{+.044} & \deltaci{+.030}{-.007}{+.065} \\
    PeptideCLM-2 MLM
      & \deltaci{+.003}{-.048}{+.059} & \deltaci{+.027}{-.034}{+.093}
      & \deltaci{-.077}{-.143}{-.020} & \deltaci{-.077}{-.147}{-.018} \\
    PeptideCLM-2 MTR
      & \deltaci{-.046}{-.085}{+.012} & \deltaci{-.012}{-.049}{+.056}
      & \deltaci{-.025}{-.079}{+.027} & \deltaci{-.026}{-.062}{+.008} \\
    PeptideCLM-2 hybrid
      & \deltaci{-.035}{-.112}{+.063} & \deltaci{-.023}{-.076}{+.060}
      & \deltaci{-.046}{-.091}{-.001} & \deltaci{-.078}{-.131}{-.034} \\
    PeptideCLM-2 hybrid, MLM start
      & \deltaci{-.029}{-.072}{+.008} & \deltaci{+.013}{-.014}{+.040}
      & \deltaci{-.038}{-.104}{+.016} & \deltaci{-.052}{-.100}{-.012} \\
    \bottomrule
  \end{tabular}
  \end{minipage}
\end{center}

\appendixparagraph{A split-dependent solvent slice.}{par:supp_cpt_protic}
A solvent-stratified reading initially suggested a success. On the \num{208}
Narita records with protic solvents, aggregate CPT-minus-reference macro-F1
is positive under scaffold splitting and reverses sign on the identical
records under peptide-GroupKFold (Table~\ref{tab_supp_cpt_protic}). Protected
linear peptides largely share a backbone, so a scaffold split can place
related peptide families on both sides of a fold. The apparent benefit
therefore depends on whether complete peptide families are held out. The
slice was examined after the aggregate evaluation and is an exploratory
diagnostic, not a pre-specified test.

\begin{center}
\small
\begin{tabular}{@{}lrr@{}}
\toprule
Split & Ordinal $\Delta$ & Binary $\Delta$ \\
\midrule
Scaffold & $+0.026$ & $+0.092$ \\
Peptide-GroupKFold & $-0.010$ & $-0.017$ \\
\bottomrule
\end{tabular}
\captionof{table}{Aggregate CPT-minus-reference macro-F1 on the \num{208}
Narita protic-solvent records under each split.}
\label{tab_supp_cpt_protic}
\end{center}

\appendixparagraph{Interpretation and limits.}{par:supp_cpt_limits}
The added MTR targets encode molecular cohesion and peptide construction,
whereas PeptSol labels a relation between a protected peptide and a solvent.
CPT changes only the peptide encoder; the downstream solvent block is fixed
and no pretraining objective requires the model to represent
peptide--solvent compatibility. The patent records also introduce solvent
families that the synthetic peptide corpus does not address. These are
plausible mechanisms for the unresolved and negative results, but the
experiments do not isolate them. The study covers one epoch, one training
seed, two architectures, and synthetic rather than measured chemistry. It
motivates testing joint peptide--solvent objectives, nested corpora with a
fixed validation set, and downstream evaluation at every corpus size; it does
not show that such objectives would succeed.

\end{document}